\documentclass{icp-preprint}
\ifdefined\pdfoutput\pdfoutput=1\fi
\usepackage[T1]{fontenc}
\usepackage[utf8]{inputenc}
\usepackage{microtype}
\setcitestyle{authoryear,round}
\hypersetup{
  pdftitle={The Intelligence Control Plane: Optimizing Intelligence per Joule and per Dollar for Agentic Tasks},
  pdfsubject={Completed-task resource accounting and agentic inference},
  pdfkeywords={Intelligence Control Plane, agentic AI, energy efficiency, inference}
}

\usepackage{amsmath,amsfonts,bm}

\def\eqref#1{equation~\ref{#1}}

\def\1{\bm{1}}

\DeclareMathAlphabet{\mathsfit}{\encodingdefault}{\sfdefault}{m}{sl}
\SetMathAlphabet{\mathsfit}{bold}{\encodingdefault}{\sfdefault}{bx}{n}

\newcommand{\NTASKS}{89}

\newcommand{\NDETERMINATE}{45}

\newcommand{\NTIERSENUM}{21}   %
\newcommand{\NTIERSSCORED}{18}   %

\newcommand{\NLOCALFIRST}{four}   %

\newcommand{\NBENCH}{4}

\newcommand{\KAPPALOW}{0.60}
\newcommand{\KAPPAHIGH}{0.75}

\newcommand{\KDEPTH}{five}                    %
\newcommand{\NRERUN}{eleven}
\newcommand{\NFELL}{ten}
\newcommand{\OPTIMISMPT}{7.04}                %
\newcommand{\OPTWORST}{18.7}                  %
\newcommand{\OPTWORSTTIER}{GLM-5.2}
\newcommand{\OPTBEST}{5.3}                    %
\newcommand{\OPTBESTTIER}{GPT-5.6-Luna}
\newcommand{\OPTBESTZ}{9.5}                   %
\newcommand{\NBEYONDSD}{five}
\newcommand{\NBEYONDSDDOWN}{four}
\newcommand{\OPTZLO}{5.2}                     %
\newcommand{\OPTZHI}{9.9}                     %
\newcommand{\ROLLSHARE}{1.3}                  %
\newcommand{\ROLLSHARELO}{0.2}                %
\newcommand{\ROLLSHAREHI}{5.1}                %
\newcommand{\PSAMEROLLLO}{0.61}               %
\newcommand{\PSAMEROLLHI}{1.00}               %
\newcommand{\PSAMETASKLO}{0.00}               %
\newcommand{\PSAMETASKHI}{0.24}               %

\newcommand{\FLIPPLAN}{GLM-5.2 $\rightarrow$ GPT-5.6-sol}
\newcommand{\FLIPESC}{13}
\newcommand{\FLIPTOT}{35}
\newcommand{\FLIPPCT}{37.1}
\newcommand{\ROLLLO}{82.0}
\newcommand{\ROLLHI}{86.5}

\newcommand{\NMETERED}{five}   %

\newcommand{\JSPANMEASURED}{5.5}              %

\newcommand{\RATIOWINOWN}{Qwen3.6-27B}
\newcommand{\RATIOWINOWNCLEARED}{49}
\newcommand{\RATIOWINOWNFAILED}{40}
\newcommand{\IPDWINOWN}{275.1}                %
\newcommand{\RATIOWINRENT}{DeepSeek-V4-Flash}
\newcommand{\RATIOWINRENTCLEARED}{59}
\newcommand{\RATIOWINRENTFAILED}{30}
\newcommand{\IPDWINRENT}{31.57}               %
\newcommand{\COMPPLAN}{DeepSeek-V4-Flash $\rightarrow$ Gemini~3.7~Flash}
\newcommand{\COMPCLEARED}{69}
\newcommand{\IPDCOMP}{5.10}                   %
\newcommand{\IPDRATIOOWN}{53.9}               %
\newcommand{\IPDRATIORENT}{6.19}              %

\newcommand{\COSTRANKRATIO}{162}              %
\newcommand{\COSTRANKRATIORENT}{2.1}          %

\newcommand{\ServMisGLM}{23.6}
\newcommand{\ServCorrGLM}{46.5}               %
\newcommand{\ServSpanLo}{7.2}                 %
\newcommand{\ServMisQwen}{0.0}
\newcommand{\ServCorrQwen}{27.0}              %
\newcommand{\ServSpanHi}{27.0}                %
\newcommand{\ServMisDS}{40.4}
\newcommand{\ServCorrDS}{47.6}               %
\newcommand{\ServSpanDS}{7.2}                %

\newcommand{\CascAccBase}{63.3\%}   %
\newcommand{\CascUSDBase}{0.0074}   %
\newcommand{\CascMultBase}{454$\times$}        %
\newcommand{\CascAccSol}{73.0\%}   %
\newcommand{\CascUSDSol}{0.1369}   %
\newcommand{\CascMultSol}{25$\times$}   %
\newcommand{\CascAccAstra}{75.7\%}   %
\newcommand{\CascUSDAstra}{0.1686}   %
\newcommand{\CascMultAstra}{19.9$\times$}   %
\newcommand{\TOKENCORRROWS}{%
DeepSeek-V4-Flash & 66.3\% & 89 & 45{,}036 & $-0.482$ \\
GLM-5.3 & 65.5\% & 87 & 32{,}159 & $-0.434$ \\
Gemma-4-31B & 28.9\% & 83 & 7{,}681 & $-0.390$ \\
Qwen3.6-27B & 55.7\% & 88 & 19{,}945 & $-0.324$ \\
GPT-5.6-Luna & 47.0\% & 83 & 12{,}722 & $-0.313$ \\
GPT-5.6-sol & 78.7\% & 89 & 5{,}971 & $-0.304$ \\
Gemini~3.1~Pro & 66.7\% & 87 & 32{,}585 & $-0.294$ \\
Sakana Fugu Ultra & 75.3\% & 89 & 28{,}487 & $-0.287$ \\
GPT-5.6-Terra & 76.7\% & 86 & 8{,}958 & $-0.265$ \\
Kimi~K3 & 76.4\% & 89 & 12{,}188 & $-0.265$ \\
MiniMax-M3 & 60.2\% & 88 & 30{,}220 & $-0.212$ \\
Opus~5 & 79.1\% & 86 & 23{,}578 & $-0.197$ \\
Opus~4.8 & 74.7\% & 87 & 11{,}823 & $-0.190$ \\
GPT-5.5 & 75.3\% & 85 & 9{,}955 & $-0.104$ \\
Gemini~3.7~Flash & 79.8\% & 89 & 20{,}458 & $-0.100$ \\}

\newcommand{\SWETASKS}{185}          %
\newcommand{\SWELOCAL}{50.3}         %
\newcommand{\SWEGATEAUC}{0.845}      %
\newcommand{\GAIATASKS}{165}         %
\newcommand{\GAIALOCAL}{66.1}        %
\newcommand{\GAIAFRONT}{74.6}        %
\newcommand{\TBFOURBOARD}{66}        %
\newcommand{\TBFOURTASKS}{63}        %
\newcommand{\TBFOUREXCL}{three}      %
\newcommand{\TBFOURLOCAL}{0.0}       %
\newcommand{\TBFOURWRONG}{24}        %
\newcommand{\TBFOURTIMEOUT}{26}      %
\newcommand{\TBLOCALPCT}{55.1}       %
\newcommand{\TBROWLOCAL}{63.3}     %
\newcommand{\ENGGAPPCT}{5.6}         %

\newcommand{\GATEAUCTB}{0.884}                %
\newcommand{\GATEAUCSWE}{0.845}               %
\newcommand{\GATEAUCPROMPTLO}{0.42}           %
\newcommand{\GATEAUCPROMPTHI}{0.55}           %
\newcommand{\LFPLAN}{Qwen3.8-27B $\rightarrow$ DeepSeek-V4-Flash $\rightarrow$ GPT-6 Astra}   %
\newcommand{\LFUSD}{0.1145}   %
\newcommand{\LFACC}{76.6\%}   %
\newcommand{\LFMULT}{29$\times$}   %
\newcommand{\LOCALJOULEMULT}{1.5$\times$}   %
\newcommand{\ANCHORACC}{84.6\%}
\newcommand{\ANCHORUSD}{3.36}
\newcommand{\OWNMULTLO}{77}   %
\newcommand{\OWNMULTHI}{122}   %
\newcommand{\GPUHOURRATE}{4.29}
\newcommand{\KJTASKSLOW}{74.5}            %
\newcommand{\KJTASKFAST}{82.7}            %
\newcommand{\KJCLEAREDSLOW}{265.1}        %
\newcommand{\KJCLEAREDFAST}{150.2}        %
\newcommand{\KJINVERT}{1.8$\times$}
\newcommand{\LOCALFAILS}{162}   %
\newcommand{\ESCFIRES}{86}   %
\newcommand{\SYMDIFF}{90}   %
\newcommand{\DISCARDEDSOLVES}{7}   %

\newcommand{\ESCATTEMPTS}{442}   %
\newcommand{\COVERONLYPLAN}{7.6\%}   %
\newcommand{\COVERONLYASTRA}{9.4\%}   %
\newcommand{\HOPICK}{41\%}   %
\newcommand{\HOIN}{77.9\%}   %
\newcommand{\HOOUT}{72.8\%}   %
\newcommand{\HOGAP}{5.1}   %
\newcommand{\HOHEAD}{76.5\%}   %
\newcommand{\HOLO}{70.5\%}   %
\newcommand{\HOHI}{82.7\%}   %

\newcommand{\DESKPLAN}{Qwen3.6-27B (Q4\_K\_M) on a 48\,GB MacBook Pro M4~Pro}
\newcommand{\DESKKJ}{17.3}   %
\newcommand{\DESKKJSOLVED}{44.8}   %
\newcommand{\GPUKJ}{77.3}   %
\newcommand{\GPUKJSOLVED}{139.5}   %
\newcommand{\MacVsGPUSolved}{3.1$\times$}   %
\newcommand{\DESKACC}{38.6\%}   %
\newcommand{\GAIALFACC}{66.7\%}           %
\newcommand{\GAIAESCFIRE}{6.1\%}          %
\newcommand{\GAIALOCALSOLO}{66.1\%}       %

\newcommand{\SPARKMEM}{121}

\newcommand{\ESCLIFTLO}{3.9}   %
\newcommand{\ESCLIFTHI}{10.0}   %
\newcommand{\LFCLOUDMULT}{3.9$\times$}   %
\newcommand{\ASTRAMEANUSD}{0.4516}   %
\newcommand{\LFUSDRENT}{1.01}   %
\newcommand{\LFMULTRENT}{3.3$\times$}   %
\newcommand{\RETRYACC}{74.8\%}   %
\newcommand{\RETRYMULT}{27$\times$}   %
\newcommand{\CascAccHead}{76.6\%}
\newcommand{\CascUSDHead}{0.1145}   %
\newcommand{\CascMultHead}{29$\times$}   %
\newcommand{\KAPPAOWNMAX}{0.782}   %
\newcommand{\NFACETSOWNNEW}{sixteen}   %
\newcommand{\NFACETSRENTNEW}{seven}   %
\newcommand{\HOCLEAR}{72\%}   %
\newcommand{\LFASTRAGAP}{2.0}   %
\newcommand{\LFFABLEGAP}{8.0}   %
\newcommand{\GATEAUCTO}{0.73}   %
\newcommand{\ESCPREMLO}{1.9}       %
\newcommand{\ESCPREMHI}{2.1}       %
\newcommand{\SIGRECALL}{half}      %

\newcommand{\CompAccGap}{3.9}       %
\newcommand{\CompMult}{23$\times$}  %
\newcommand{\PanelCAcc}{74.2\%}
\newcommand{\PanelCUSD}{0.1399}

\newcommand{\MULTAMORT}{3.3$\times$}   %
\newcommand{\ASTRAESCPREM}{1.96}   %
\newcommand{\CascAccGLMAstra}{78.1\%}   %
\newcommand{\CascUSDGLMAstra}{0.1300}   %
\newcommand{\CascMultGLMAstra}{26$\times$}   %
\newcommand{\NLMTOLD}{two}   %
\newcommand{\NLMTNEW}{four}   %
\newcommand{\JUDGEACC}{77.1\%}   %
\newcommand{\JUDGEMULT}{27$\times$}   %
\newcommand{\JUDGEGAIN}{0.4}   %
\newcommand{\JUDGEAUCALL}{0.80}   %
\newcommand{\JUDGEAUCCOMP}{0.62}   %
\newcommand{\QKJSOLVED}{483}   %
\newcommand{\GLMKJSOLVED}{737}   %
\newcommand{\NTIERSENUMWORD}{twenty-one}   %
\newcommand{\EINFLIGHT}{14.2}   %
\newcommand{\EONEUSD}{12.85}   %
\newcommand{\HEADONEUSD}{12.96}   %
\newcommand{\GLMINFLIGHT}{10.6}   %
\newcommand{\ACCSPANPP}{50.5}   %

\renewcommand{\ACCSPANPP}{61.3}
\renewcommand{\ANCHORACC}{91.4\%}
\renewcommand{\ANCHORUSD}{4.15}
\newcommand{\ASTRADEPTH}{1.09}
\renewcommand{\ASTRAESCPREM}{1.79}
\newcommand{\ASTRAESCPREMHEAD}{1.96}
\renewcommand{\ASTRAMEANUSD}{0.450}
\newcommand{\AmortYears}{three}
\renewcommand{\COVERONLYASTRA}{7.0\%}
\renewcommand{\COVERONLYPLAN}{3.9\%}
\renewcommand{\CascAccAstra}{87.8\%}
\renewcommand{\CascAccBase}{75.4\%}

\newcommand{\CascAccFlash}{89.6\%}
\renewcommand{\CascAccGLMAstra}{89.1\%}

\renewcommand{\CascAccHead}{86.3\%}
\newcommand{\CascAccOpen}{83.3\%}
\newcommand{\CascAccPMAstra}{5.7}
\newcommand{\CascAccPMAstraT}{5.9}
\newcommand{\CascAccPMBase}{7.6}

\newcommand{\CascAccPMFlash}{5.3}
\newcommand{\CascAccPMGLMAstra}{5.6}

\newcommand{\CascAccPMHead}{5.9}
\newcommand{\CascAccPMOpen}{6.4}

\newcommand{\CascAccPMSol}{5.9}

\renewcommand{\CascAccSol}{85.8\%}

\newcommand{\CascClosedGLMAstra}{15.5\%}

\newcommand{\CascClosedHead}{7.6\%}

\renewcommand{\CascMultAstra}{20$\times$}
\renewcommand{\CascMultBase}{1{,}041$\times$}

\newcommand{\CascMultFlash}{65$\times$}
\renewcommand{\CascMultGLMAstra}{30$\times$}

\renewcommand{\CascMultHead}{53$\times$}

\newcommand{\CascMultOpen}{401$\times$}

\renewcommand{\CascMultSol}{22$\times$}

\newcommand{\CascRentBase}{0.336}

\renewcommand{\CascUSDAstra}{0.205}
\renewcommand{\CascUSDBase}{0.0040}

\newcommand{\CascUSDFlash}{0.064}
\renewcommand{\CascUSDGLMAstra}{0.138}

\renewcommand{\CascUSDHead}{0.078}
\newcommand{\CascUSDOpen}{0.010}

\renewcommand{\CascUSDSol}{0.187}

\renewcommand{\CompAccGap}{5.1}
\renewcommand{\CompMult}{53$\times$}
\renewcommand{\DESKACC}{66.4\%}
\newcommand{\DESKALLPHRASE}{Every desk machine, the laptop included,}
\newcommand{\DESKCUT}{33\%}
\newcommand{\DESKGPUGAP}{11.1}
\newcommand{\DESKGPUSENT}{the batched H200 draws fewer joules per task it solves than that desk-class machine: \GPUKJSOLVED\ against \DESKKJSOLVED\,kJ at the wall, \MacVsGPUSolved\ fewer (paired 95\% interval \MacVsGPUSolvedCI), because the 48\,GB laptop's slower attempts lose solves to the time budget; per attempted task the laptop draws \DESKKJ\,kJ and the batched H200 \GPUKJ\,kJ.}
\renewcommand{\DESKKJ}{127}
\renewcommand{\DESKKJSOLVED}{191}
\renewcommand{\DESKPLAN}{Qwen3.8-27B (Q4\_K\_M) on a 48\,GB MacBook Pro M4~Pro}
\renewcommand{\DISCARDEDSOLVES}{32}
\renewcommand{\EINFLIGHT}{14.2}
\renewcommand{\EONEUSD}{1.29}
\renewcommand{\ESCATTEMPTS}{445}
\newcommand{\ESCCAUGHT}{79}
\renewcommand{\ESCFIRES}{111}
\renewcommand{\ESCLIFTHI}{8.9}
\renewcommand{\ESCLIFTLO}{6.7}
\renewcommand{\ESCPREMHI}{2.1}
\renewcommand{\ESCPREMLO}{1.7}
\newcommand{\FACETABOVEPHRASE}{no plan we cost reaches further}
\newcommand{\FACETNARROWN}{Qwen3.8-27B alone on a 48\,GB MacBook Pro M4~Pro at the lowest capabilities, then Qwen3.8-27B alone on a MacBook Pro M5~Max, then Qwen3.8-Flash-Next alone on two owned H200s, then Qwen3.8-27B retried once through GLM-5.3 to GPT-6~Astra, then Qwen3.8-Flash-Next through GLM-5.3 to GPT-6~Astra}
\newcommand{\FACETTOPOWNACC}{89.6}
\renewcommand{\GAIAESCFIRE}{6.1\%}
\renewcommand{\GAIAFRONT}{84.0}
\renewcommand{\GAIALFACC}{74.9\%}
\renewcommand{\GAIALOCAL}{66.0}
\renewcommand{\GAIALOCALSOLO}{66.0\%}
\renewcommand{\GATEAUCSWE}{0.845}
\renewcommand{\GATEAUCTB}{0.88}
\renewcommand{\GATEAUCTO}{0.90}
\newcommand{\GLMCAMPAIGNS}{45{,}822}
\newcommand{\GLMESCPREM}{1.88}
\renewcommand{\GLMINFLIGHT}{10.6}
\renewcommand{\GLMKJSOLVED}{645}
\newcommand{\GLMRATIO}{75}

\renewcommand{\GPUKJ}{123}
\renewcommand{\GPUKJSOLVED}{159}
\newcommand{\HEADONEMULT}{2.3$\times$}
\renewcommand{\HEADONEUSD}{1.84}
\newcommand{\HEADRATIO}{11.4}
\renewcommand{\HOCLEAR}{100\%}
\renewcommand{\HOGAP}{1.4}
\renewcommand{\HOHEAD}{86.3\%}
\renewcommand{\HOHI}{91.3\%}
\renewcommand{\HOIN}{87.0\%}
\renewcommand{\HOLO}{81.3\%}
\renewcommand{\HOOUT}{85.6\%}
\renewcommand{\HOPICK}{93\%}

\renewcommand{\JSPANMEASURED}{6.5}
\renewcommand{\JUDGEACC}{82.5\%}
\renewcommand{\JUDGEAUCALL}{0.89}
\renewcommand{\JUDGEAUCCOMP}{0.88}
\renewcommand{\JUDGEGAIN}{3.8}
\renewcommand{\JUDGEMULT}{91$\times$}

\renewcommand{\KAPPAHIGH}{0.85}
\newcommand{\KAPPALOCALTOP}{0.75}
\renewcommand{\KAPPALOW}{0.60}

\newcommand{\KAPPANOTLOCALFIRST}{0.80}
\renewcommand{\KAPPAOWNMAX}{0.841}

\newcommand{\LADDERNARRENT}{Qwen3.8-27B alone on a 48\,GB MacBook Pro M4~Pro is cheapest from 0.60 to 0.65, Qwen3.8-Flash-Next alone on two H200s from 0.70 to 0.80, and GPT-5.6-sol served alone at 0.85}
\newcommand{\LADDERNARROWN}{Qwen3.8-27B alone on a 48\,GB MacBook Pro M4~Pro is cheapest from 0.60 to 0.65, Qwen3.8-27B alone on a MacBook Pro M5~Max from 0.70 to 0.75, Qwen3.8-Flash-Next alone on two owned H200s at 0.80, and Qwen3.8-Flash-Next through GLM-5.3 to GPT-6~Astra at 0.85}
\newcommand{\LADDERNOTLOCALOWN}{at 0.80 Qwen3.8-Flash-Next alone on two owned H200s is cheaper, and at 0.85 Qwen3.8-Flash-Next through GLM-5.3 to GPT-6~Astra}

\renewcommand{\LFACC}{86.3\%}
\newcommand{\LFACCCI}{[80.4, 92.2]}
\renewcommand{\LFASTRAGAP}{3.1}
\newcommand{\LFASTRAGAPCI}{[$-$1.8, 8.1]}

\newcommand{\LFASTRARENTCMP}{2.0$\times$ the cost of GPT-6~Astra served alone, because the laptop's amortized list price adds \$\CascRentBase\ to every task and GLM-5.3 pays for its share of eight H200s at the \GLMINFLIGHT\ tasks its campaign kept in flight, \$\TBGLMRent\ per attempt before the escalation premium; on this basis GPT-5.6-sol, GPT-6~Astra, and GPT-5.6-Terra served alone are each both more accurate and cheaper than the plan (GPT-5.6-Terra at its leaderboard \TBTerraAAAcc\% and \$\TBTerraAAUSD, Figure~\ref{fig:ipd-ipj}), and Qwen3.8-27B escalating straight to GPT-6~Astra is the cheapest composition that reaches the headline's accuracy (\S\ref{sec:middleware})}

\newcommand{\LFCLOSEDSHARE}{7.6\%}

\renewcommand{\LFCLOUDMULT}{5.8$\times$}
\newcommand{\LFFABLEFIVEGAP}{1.7}
\renewcommand{\LFFABLEGAP}{5.1}

\newcommand{\LFLOCALSHARE}{75.1\%}
\renewcommand{\LFMULT}{53$\times$}

\newcommand{\LFMULTCI}{[33$\times$, 104$\times$]}
\renewcommand{\LFMULTRENT}{4.7$\times$}

\renewcommand{\LFPLAN}{Qwen3.8-27B $\rightarrow$ GLM-5.3 $\rightarrow$ GPT-6 Astra}
\newcommand{\LFSOLMULT}{4.9$\times$}
\renewcommand{\LFUSD}{0.078}

\renewcommand{\LFUSDRENT}{0.887}
\renewcommand{\LOCALFAILS}{109}
\renewcommand{\LOCALJOULEMULT}{3.0$\times$}
\newcommand{\MACTABTITLE}{On the same tasks, a datacenter accelerator serving sixteen agents completes a solved task for \MacVsGPUSolved\ fewer joules than the 48\,GB laptop, and one serving a single agent for \MachMFourProVsOne\ more.}

\newcommand{\MCLadderOwn}{four in 40\%, three in 32\%, two in 21\%, five in 6\%, one in under 1\%, and zero in under 1\%}
\newcommand{\MCLadderRent}{two in 82\%, four in 10\%, three in 6\%, and one in 3\%}
\newcommand{\MCMacAhead}{4\%}
\newcommand{\MCMacVsGPUHi}{0.97}
\newcommand{\MCMacVsGPULo}{0.64}
\newcommand{\MCNDRAWS}{400}

\renewcommand{\MULTAMORT}{4.7$\times$}

\renewcommand{\MacVsGPUSolved}{1.2$\times$}
\newcommand{\MacVsGPUSolvedCI}{[1.04, 1.41]}

\renewcommand{\NFACETSOWNNEW}{five}
\renewcommand{\NFACETSRENTNEW}{four}
\newcommand{\NLMTALL}{six}
\renewcommand{\NLMTNEW}{four}
\renewcommand{\NLMTOLD}{three}
\newcommand{\NLMTOTHER}{two}

\newcommand{\NLMTRENTOF}{two}

\renewcommand{\NLOCALFIRST}{five}
\renewcommand{\NMETERED}{six}
\renewcommand{\NTIERSENUM}{21}
\renewcommand{\NTIERSENUMWORD}{twenty-one}
\renewcommand{\NTIERSSCORED}{18}
\newcommand{\OWNFACETSHAVE}{all of which have}
\renewcommand{\OWNMULTHI}{115}
\renewcommand{\OWNMULTLO}{53}
\newcommand{\PROVKJMAX}{540.8}
\newcommand{\PROVKJMIN}{82.7}
\renewcommand{\PanelCAcc}{86.3\%}

\newcommand{\PanelCNoClosed}{92.4\%}

\renewcommand{\PanelCUSD}{0.078}
\renewcommand{\QKJSOLVED}{219}
\newcommand{\QWENCAMPAIGNS}{58{,}594}
\newcommand{\QWENIPD}{260.2}
\newcommand{\QWENIPJ}{6.30}
\newcommand{\QWENRATIO}{53}
\newcommand{\QWENSIXLBACC}{60.7}
\newcommand{\RENTDOMPROSE}{GPT-5.6-sol, GPT-6~Astra, and GPT-5.6-Terra served alone are each both}
\newcommand{\RENTFACETSHAVE}{of which three have}
\renewcommand{\RETRYACC}{84.1\%}
\newcommand{\RETRYLOCAL}{89.1\%}
\renewcommand{\RETRYMULT}{83$\times$}

\newcommand{\RentClosedX}{3.3$\times$}
\renewcommand{\SIGRECALL}{seven tenths}
\newcommand{\SOLESCPREM}{1.93}
\renewcommand{\SPARKMEM}{128}

\renewcommand{\SWEGATEAUC}{0.845}
\renewcommand{\SWELOCAL}{73.0}
\renewcommand{\SWETASKS}{500}
\renewcommand{\SYMDIFF}{62}

\renewcommand{\TBFOURLOCAL}{5.6}

\renewcommand{\TBFOURTASKS}{66}
\renewcommand{\TBFOURTIMEOUT}{28}
\renewcommand{\TBFOURWRONG}{34}

\newcommand{\TBGLMIPD}{64.1}
\newcommand{\TBGLMIPJ}{1.55}
\newcommand{\TBOpenBelowGLM}{0.6}

\renewcommand{\TBROWLOCAL}{75.4}
\newcommand{\TBTerraAAAcc}{88.0}
\newcommand{\TBTerraAAUSD}{0.573}

\newcommand{\XBObsCostHi}{2.5$\times$}
\newcommand{\XBObsCostLo}{1.8}
\newcommand{\XBObsGapHi}{3.1}
\newcommand{\XBObsGapLo}{2.8}

\providecommand{\AltFormat}{Q4\_K\_M}

\providecommand{\DutyPct}{50}

\providecommand{\GAIAAstraTAcc}{84.0}
\providecommand{\GAIAAstraTUSD}{0.340}

\providecommand{\GAIAGLMFirstAcc}{84.8}
\providecommand{\GAIAGLMFirstClosed}{19.9}

\providecommand{\GAIAGLMFirstOwn}{0.133}

\providecommand{\GAIAGLMFirstVsAstra}{0.8}
\providecommand{\GAIAGLMFirstVsAstraOwnCost}{2.6$\times$}

\providecommand{\GAIALFAcc}{74.9}
\providecommand{\GAIALFClosed}{7.2}
\providecommand{\GAIALFFire}{35.0}

\providecommand{\GAIALFLift}{2.4}

\providecommand{\GAIALFOwn}{0.048}

\providecommand{\GAIALFVsGLMFirst}{9.9}

\providecommand{\GAIASigDepAUC}{0.60}

\providecommand{\HeadFormat}{Q4\_0}   %

\providecommand{\KDEPTH}{five}

\providecommand{\MacVsGPUSolvedCI}{[0.71, 0.97]}
\providecommand{\MachAccMax}{78.3}
\providecommand{\MachAccMin}{66.4}

\providecommand{\MachHBatchCut}{3}   %
\providecommand{\MachHBatchKJ}{123}   %
\providecommand{\MachHBatchKJPM}{24}   %

\providecommand{\MachHBatchKJSolvedPM}{40}

\providecommand{\MachHOneKJ}{603}   %
\providecommand{\MachHOneKJPM}{132}   %
\providecommand{\MachHOneKJSolved}{770}
\providecommand{\MachHOneKJSolvedPM}{202}

\providecommand{\MachHTwoFlashAcc}{83.8}

\providecommand{\MachMFiveMaxAcc}{73.9}

\providecommand{\MachMFiveMaxAccTimeout}{4.9}   %

\providecommand{\MachMFiveMaxKJ}{209}   %
\providecommand{\MachMFiveMaxKJPM}{33}   %
\providecommand{\MachMFiveMaxKJSolved}{283}
\providecommand{\MachMFiveMaxKJSolvedPM}{68}

\providecommand{\MachMFiveMaxQZeroAcc}{75.4}

\providecommand{\MachMFiveMaxQZeroAccTimeout}{2.0}   %

\providecommand{\MachMFiveMaxQZeroCut}{8}   %
\providecommand{\MachMFiveMaxQZeroKJ}{165}   %
\providecommand{\MachMFiveMaxQZeroKJPM}{32}   %
\providecommand{\MachMFiveMaxQZeroKJSolved}{219}
\providecommand{\MachMFiveMaxQZeroKJSolvedPM}{56}

\providecommand{\MachMFourMaxKJ}{247}   %
\providecommand{\MachMFourMaxKJPM}{34}   %
\providecommand{\MachMFourMaxKJSolved}{347}
\providecommand{\MachMFourMaxKJSolvedPM}{80}

\providecommand{\MachMFourProKJPM}{14}   %

\providecommand{\MachMFourProKJSolvedPM}{42}

\providecommand{\MachMFourProVsOne}{4.0$\times$}

\providecommand{\MachMThreeUltraKJ}{353}   %
\providecommand{\MachMThreeUltraKJPM}{56}   %
\providecommand{\MachMThreeUltraKJSolved}{478}
\providecommand{\MachMThreeUltraKJSolvedPM}{114}

\providecommand{\MachSparkKJ}{296}   %
\providecommand{\MachSparkKJPM}{39}   %
\providecommand{\MachSparkKJSolved}{422}
\providecommand{\MachSparkKJSolvedPM}{97}

\providecommand{\MachStrixKJ}{392}   %
\providecommand{\MachStrixKJPM}{52}   %
\providecommand{\MachStrixKJSolved}{556}
\providecommand{\MachStrixKJSolvedPM}{126}

\providecommand{\NBENCH}{four}

\providecommand{\NTASKS}{89}

\providecommand{\RuleAltAcc}{85.9}   %

\providecommand{\RuleFPR}{0.096}   %
\providecommand{\RuleFreeAcc}{88.3}   %
\providecommand{\RuleFreeLocal}{49.0}   %
\providecommand{\RuleGiveUp}{2.0}   %
\providecommand{\RuleMaxClosed}{10\%}   %
\providecommand{\RuleMinLocal}{75\%}   %
\providecommand{\RuleMinMult}{20$\times$}   %
\providecommand{\RuleRecall}{0.69}   %

\providecommand{\SWEGLMFirstAcc}{86.3}

\providecommand{\SWEGLMFirstClosed}{20.5}

\providecommand{\SWEGLMFirstOwn}{0.253}

\providecommand{\SWEHeadAcc}{83.2}

\providecommand{\SWEHeadClosed}{8.1}

\providecommand{\SWEHeadNoClosed}{91.9}
\providecommand{\SWEHeadOwn}{0.102}

\providecommand{\SWEHeadVsSol}{1.2}
\providecommand{\SWEHeadVsSolCost}{1.2$\times$}
\providecommand{\SWELFVsGLMFirst}{3.1}
\providecommand{\SWELFVsGLMFirstCost}{2.5$\times$}

\providecommand{\SWEOpusTAcc}{92.0}
\providecommand{\SWEOpusTUSD}{7.81}

\providecommand{\TBAstraTAcc}{89.4}
\providecommand{\TBAstraTMult}{9.2$\times$}

\providecommand{\TBAstraTUSD}{0.450}

\providecommand{\TBFAAFableOneAcc}{55.0}
\providecommand{\TBFAAFableOneUSD}{14.16}
\providecommand{\TBFAstraTAcc}{59.6}
\providecommand{\TBFAstraTMult}{2.6$\times$}
\providecommand{\TBFAstraTUSD}{5.46}

\providecommand{\TBFGLMFirstAcc}{60.0}

\providecommand{\TBFGLMFirstClosed}{53.8}
\providecommand{\TBFGLMFirstEightyAcc}{47.7}

\providecommand{\TBFGLMFirstEightyClosed}{14.8}

\providecommand{\TBFGLMFirstEightyMult}{13$\times$}
\providecommand{\TBFGLMFirstEightyNoClosed}{85.2}
\providecommand{\TBFGLMFirstEightyOwn}{1.05}

\providecommand{\TBFGLMFirstMult}{3.7$\times$}
\providecommand{\TBFGLMFirstNinetyAcc}{53.7}

\providecommand{\TBFGLMFirstNinetyClosed}{31.2}

\providecommand{\TBFGLMFirstNinetyMult}{6.4$\times$}
\providecommand{\TBFGLMFirstNinetyNoClosed}{68.8}
\providecommand{\TBFGLMFirstNinetyOwn}{2.20}

\providecommand{\TBFGLMFirstNoClosed}{46.2}
\providecommand{\TBFGLMFirstOwn}{3.79}

\providecommand{\TBFLocalSaves}{110}   %

\providecommand{\TBFQwenAcc}{5.6}

\providecommand{\TBFlashAAAcc}{86.1}

\providecommand{\TBFlashRepGap}{1.2}   %

\providecommand{\TBGLMAcc}{83.8}

\providecommand{\TBGLMKJ}{541}
\providecommand{\TBGLMOwn}{0.013}
\providecommand{\TBGLMRent}{0.982}

\providecommand{\TBHeadAcc}{86.3}

\providecommand{\TBHeadClosed}{7.6}

\providecommand{\TBHeadDCRent}{0.673}

\providecommand{\TBHeadMid}{17.3}

\providecommand{\TBHeadOwn}{0.078}

\providecommand{\TBHeadRent}{0.887}

\providecommand{\TBMaxRepGap}{0.1}
\providecommand{\TBOpenAcc}{83.3}

\providecommand{\TBOpenKJ}{429}

\providecommand{\TBOpenLocal}{75.1}   %

\providecommand{\TBQwenOwn}{0.0030}
\providecommand{\TBQwenRent}{0.157}

\providecommand{\TBSolTAcc}{89.4}

\providecommand{\TBSolTUSD}{0.380}

\providecommand{\TBTwoAstraClosed}{24.9}

\providecommand{\TBTwoAstraOwn}{0.205}

\providecommand{\TBTwoAstraRent}{0.556}

\usepackage{hyperref}
\usepackage{url}
\usepackage{xurl}   %
\usepackage{graphicx}
\usepackage{booktabs}
\usepackage{tabularx}
\newcommand{\mdl}[1]{\mbox{#1}}
\usepackage{xcolor}
\usepackage{colortbl}
\newcommand{\dotline}{\specialrule{0.25pt}{1.5pt}{1.5pt}}
\definecolor{hlrow}{gray}{0.90}
\usepackage{amssymb}
\usepackage{amsthm}
\newtheorem{proposition}{Proposition}
\newtheorem{remark}{Remark}

\title{The Intelligence Control Plane:\\
{\mdseries Optimizing Intelligence per Joule\\
and per Dollar for Agentic Tasks}}

\author{%
  Jon~Saad-Falcon$^{*1}$ \And
  Avanika~Narayan$^{*1}$ \And
  Catherine~Deng$^{*1}$ \\
  Ravenor~Davion$^{1}$ \And
  Elliot~Slusky$^{1}$ \And
  Amirreza~Zeinali$^{1}$ \\
  Matthew~Hart$^{1}$ \And
  John~Hennessy$^{1}$ \\
  Azalia~Mirhoseini$^{1}$ \And
  Christopher~R\'e$^{1}$%
}
\affiliations{%
  $^{*}$\,Equal contribution.\quad
  $^{1}$\,Stanford University%
}
\hypersetup{pdfauthor={Jon Saad-Falcon, Avanika Narayan, Catherine Deng, Ravenor Davion, Elliot Slusky, Amirreza Zeinali, Matthew Hart, John Hennessy, Azalia Mirhoseini, Christopher R\'e}}
\date{}
\code{https://github.com/HazyResearch/intelligence-per-watt}
\website{https://www.intelligence-per-watt.ai/}

\heroabstract{%
Language model inference is shifting toward agentic tasks that run for hundreds of model turns, so deployments should be evaluated per completed task rather than per model query. Completing a task spans the \textbf{models} that run, the \textbf{middleware} that serves them, and the \textbf{machines} they run on. We call this decision space the \emph{Intelligence Control Plane} and one instantiation within it an \emph{Intelligence System}, and we measure completed-task cost in dollars and joules across \NTIERSSCORED\ model tiers on TerminalBench~V2.1, SWE-bench Verified, GAIA, and Terminal-Bench~4.0. We find that a simple structure, \emph{local-first escalation}, performs strongly: a local model attempts every task, and only its observed failures escalate, first to an open-weight model on owned accelerators and then to a provider model. On TerminalBench~V2.1 this Intelligence System keeps \LFLOCALSHARE\ of tasks on a laptop and sends \LFCLOSEDSHARE\ to a closed-source provider, reaching \LFACC\ at \LFMULT\ lower cost than the Claude Fable~5.1 anchor on owned hardware, and on that basis no single model we measure is both more accurate and cheaper. The laptop draws more joules per solved task than a datacenter accelerator serving sixteen agents, but the deployment owns it rather than renting it, so each task is charged only for electricity. Local-first escalation repeats its result on SWE-bench Verified but not on GAIA, where local failures are hard to observe, or Terminal-Bench~4.0, where the local model rarely succeeds; there the most accurate system starts from the open-weight model. Which system is cheapest depends on the accuracy target and on whether accelerators are owned or rented, so a deployment should fix a strategy rather than a configuration and re-select models, middleware, and machines as new ones become available.
}

\begin{document}
\maketitle

\section{Introduction}
\label{sec:intro}

\begin{figure}[t]
    \centering
    \includegraphics[width=\textwidth]{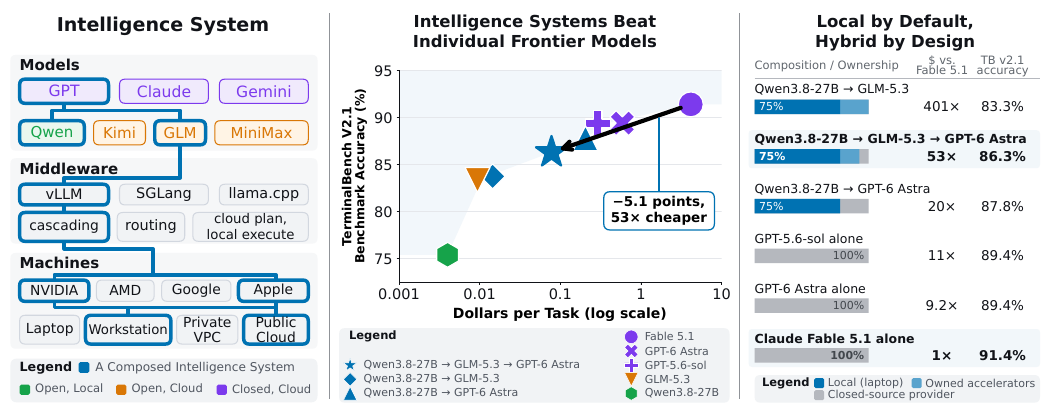}
    \caption{\textbf{Intelligence Control Plane (ICP) overview.} \textbf{Left:} an Intelligence System binds a model, a middleware stack, and a machine; highlighted boxes trace one composed system. \textbf{Middle:} a local model on a laptop escalating through owned accelerators to a frontier provider comes within \CompAccGap\ points of the Claude Fable~5.1 anchor at \CompMult\ lower cost per task, a point no individual model occupies (overlapping markers are offset slightly). \textbf{Right:} the three-stage system completes \PanelCAcc\ of TerminalBench~V2.1 at \$\PanelCUSD\ per task, with \LFLOCALSHARE\ of tasks finishing on the laptop and \PanelCNoClosed\ never reaching a closed-source provider.}
    \label{fig:stack}
\end{figure}

Language model inference is shifting from single-turn chat toward \emph{agentic} workloads: multi-turn, tool-using tasks that plan, execute commands, observe results, and iterate until a task is complete \citep{terminalbench2026,swebench,gaia,taubench}. Deployment practice has not followed. We still meter, price, and rank inference as though a task were a single model call, although an agentic task may span hundreds of model turns and tool calls across more than one model and more than one accelerator. A per-query price depends only on the model and the accelerator it runs on; it does not measure the cost of completing the task. It is also gameable: because it charges for attempts rather than outcomes, a system can lower its per-query cost by abandoning tasks, which Appendix~\ref{app:formal} shows is optimal even under a ratio of solved tasks to resources. Comparing agentic systems requires accounting for the full execution, including failed and discarded work, in dollars, joules, and time.

In practice it is difficult to price a completed task, because the number of ways to produce one has exploded. A deployment must choose a model (open- or closed-weight), an inference engine \citep{vllm} and its kernels \citep{triton}, a serving and orchestration strategy, and a machine, which can range from a single desk-class accelerator to a rented multi-accelerator node to a closed provider that discloses neither its model nor its hardware. The resource cost of the resulting execution paths differs by orders of magnitude, yet practitioners choose among them with limited visibility: providers meter tokens and report aggregate bills, leaderboards rank capability \citep{chatbotarena}, cost has only recently been reported alongside capability \citep{artificialanalysis}, and energy is rarely reported at all. Deployment is therefore no longer only a choice of model. Measured per completed task, it is a choice of execution path across models, middleware, and machines, a large and expanding space that prior work has studied only in parts.

The methods that choose among these paths have not been compared on completed tasks. At a higher level, query routing \citep{routellm}, cascades \citep{frugalgpt}, objective-driven serving \citep{dynamollm}, and local-cloud collaboration \citep{minions} solve the same optimization problem: minimize resource consumption subject to a capability target over the joint space of models, middleware, and machines. They differ only in which of those coordinates they hold fixed (Appendix~\ref{app:related} reviews them, with inference energy measurement and compound AI systems \citep{zaharia2024compound}). That comparison is harder than it looks, for three reasons. A cheap first attempt does not make a cheap composed system: the tasks a local stage hands on are the hard ones, and they consume \ESCPREMLO\ to \ESCPREMHI\ times the output tokens of an average task on the model that receives them, so pricing the escalated work at a tier average undercharges it. A deployed policy cannot see correctness: the escalation signal we use fires on about \SIGRECALL\ of failed attempts, and it also escalates, and discards, some answers that were already correct. And a serving node runs many tasks at once, so a task's energy cannot be read off its own power trace without charging the same accelerator-seconds to several tasks (\S\ref{sec:measure}). When we make the comparison on those terms, we find that on TerminalBench~V2.1 a simple structure dominates the space: a competent cheap or owned first stage, followed by execution-aware escalation.

Resource-optimal configurations are also likely to be short-lived. New models and accelerators (Appendix~\ref{app:fleet}), serving systems, and prices arrive on a timescale shorter than a deployment's lifetime, so the plan that minimizes resources for a workload today need not be the one that minimizes them a quarter later. A useful deployment strategy must therefore separate the properties of a particular configuration from the structures that remain effective as the available systems change.

We organize this fragmented deployment landscape into the \emph{Intelligence Control Plane} (ICP), which describes execution along three coordinates: the \textbf{models} that run, the \textbf{middleware} that serves them, and the \textbf{machines} they run on. One instantiation within it, a model bound to a middleware stack bound to a machine, is an \emph{Intelligence System}. In the plane, those literatures are commensurable, because each becomes a policy over the same coordinates rather than a method of its own (Appendix~\ref{app:related}). The plane is the space a deployment selects within. This paper asks:

\begin{quote}
\emph{Which models, middleware, and machines achieve a specified level of capability while minimizing the total resources for completion, in joules or in dollars?}
\end{quote}

\paragraph{Contributions.} Each contribution answers one of the problems raised above, in the order they were raised.

\begin{itemize}
    \item \textbf{Completed-task resource accounting.} Providers meter tokens and leaderboards rank capability, so no source reports what finishing a task costs. Over a measured subset of the plane rather than an exhaustive search, we report per completed task the accuracy of \NTIERSSCORED\ model tiers on TerminalBench~V2.1, their dollars and tokens, joules (wherever we meter the accelerator), and latency (where the harness records a distribution), on both an owned and a rented cost basis, with GAIA, SWE-bench Verified, and Terminal-Bench~4.0 reported beside it (\S\ref{sec:space}). Behind a closed provider, energy is structurally unknowable, which is a limit of disclosure rather than of instrumentation.
    \item \textbf{A common comparison of execution plans.} Routing, cascades, objective-driven serving, and local-cloud division of labor each hold a different coordinate fixed (Appendix~\ref{app:related}). Compared on TerminalBench~V2.1, a \emph{local-first escalation}, in which a local model attempts every task and only its observed failures go on, reaches \LFACC\ as \LFPLAN, with \LFLOCALSHARE\ of tasks on a laptop and \LFCLOSEDSHARE\ at a closed-source provider: within \LFASTRAGAP\ points of the strongest single model we measure at \LFCLOUDMULT\ lower cost, and \LFMULT\ below the Claude Fable~5.1 anchor on owned hardware (Figure~\ref{fig:stack}; \S\ref{sec:envelope}). It works because the local attempt's errors, time budget, and trace separate solved from failed attempts at \GATEAUCTO\ AUC over all graded attempts; prompt-time signals, which cannot read that evidence, reach \GATEAUCPROMPTLO\ to \GATEAUCPROMPTHI\ on the attempts that complete (\S\ref{sec:signal}). SWE-bench Verified repeats the result; on GAIA, whose local failures are silent, and on Terminal-Bench~4.0, where the local model rarely succeeds, the most accurate system starts from the open-weight model instead (\S\ref{sec:envelope}).
    \item \textbf{What decides the cheapest system.} The cheapest Intelligence System changes with the capability target and with the local models available. On owned hardware it starts from a local stage at \NLMTNEW\ of the \NLMTALL\ targets from \KAPPALOW\ to \KAPPAHIGH\ on TerminalBench~V2.1 (at the other \NLMTOTHER\ from an open-weight model on owned accelerators), and with Qwen3.6-27B as the newest local model at \NLMTOLD\ of them, so a stronger local model extends how far the structure reaches (\S\ref{sec:objectives}). On the rented basis a local stage is cheapest at \NLMTRENTOF\ of them, and the cost basis instead decides which composition wins (\S\ref{sec:middleware}). A deployment should therefore select a strategy rather than a configuration (Appendices~\ref{app:plane} and~\ref{app:discussion}).
\end{itemize}

\S\ref{sec:space} defines the systems and the measurement protocol, and \S\ref{sec:findings} reports the results behind each contribution. \S\ref{sec:conclusion} states what they imply, and Appendix~\ref{app:discussion} what they do not support.

\section{Methods}
\label{sec:space}

\begin{figure}[t]
    \centering
    \includegraphics[width=0.95\textwidth]{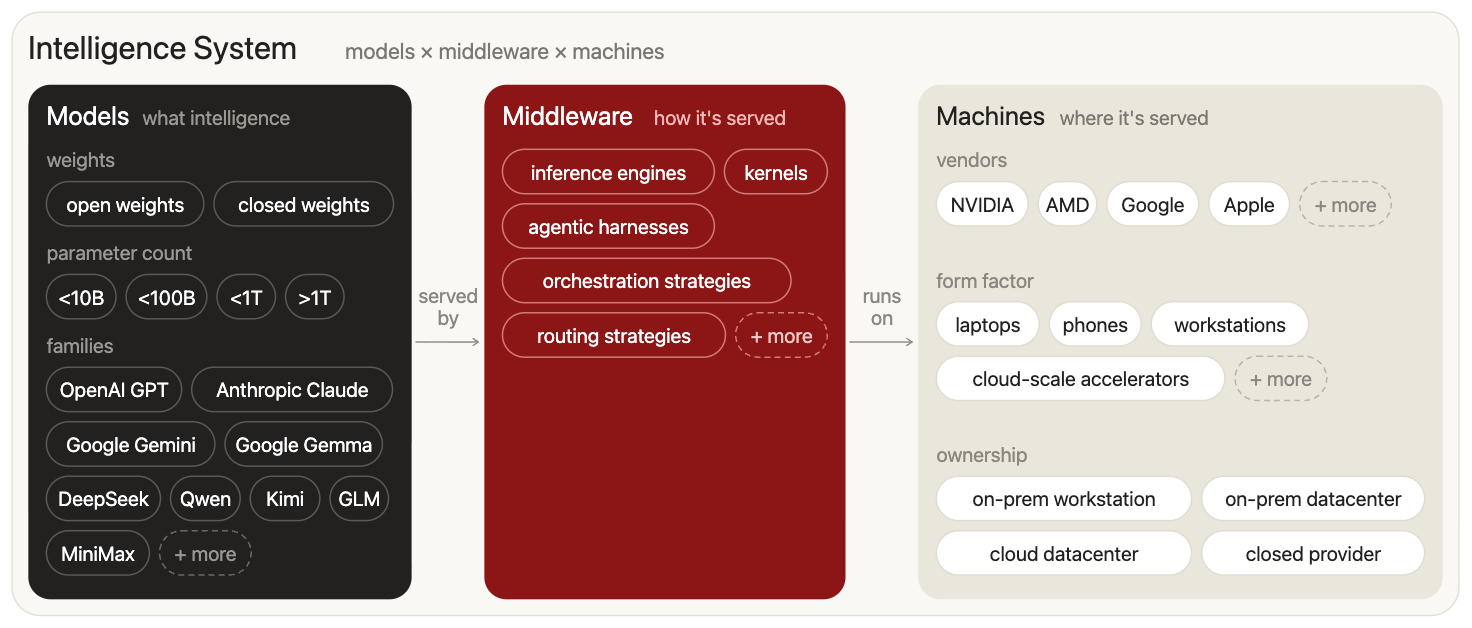}
    \caption{\textbf{The three axes of the Intelligence Control Plane, and the coordinates this paper scores within each.} Dashed entries mark what each axis admits beyond what we enumerate. Appendix~\ref{app:tiers} lists the model tiers, and Tables~\ref{tab:middleware} and~\ref{tab:machines} the middleware and machines we score.}
    \label{fig:axes}
\end{figure}

An Intelligence System is one instantiation of the Intelligence Control Plane, so specifying what we measure means specifying the three axes and the protocol that prices a completed outcome across them. Figure~\ref{fig:axes} shows the axes and the coordinates we score within each; Appendix~\ref{app:space} gives the coordinates held fixed within each. Unlike prior work, which selects models on fixed hardware \citep{routellm,frugalgpt}, configures a fixed model against a declared objective \citep{mark,dynamollm}, measures the energy of a single inference or an aggregate fleet \citep{samsi2023,ipw2025}, or composes model calls while treating each model as an endpoint \citep{zaharia2024compound,khattab2023dspy}, an Intelligence System is selected and measured across all three axes (Appendix~\ref{app:related}).

\subsection{Middleware}
\label{sec:middleware-def}

\begin{figure}[t]
    \centering
    \includegraphics[width=\textwidth]{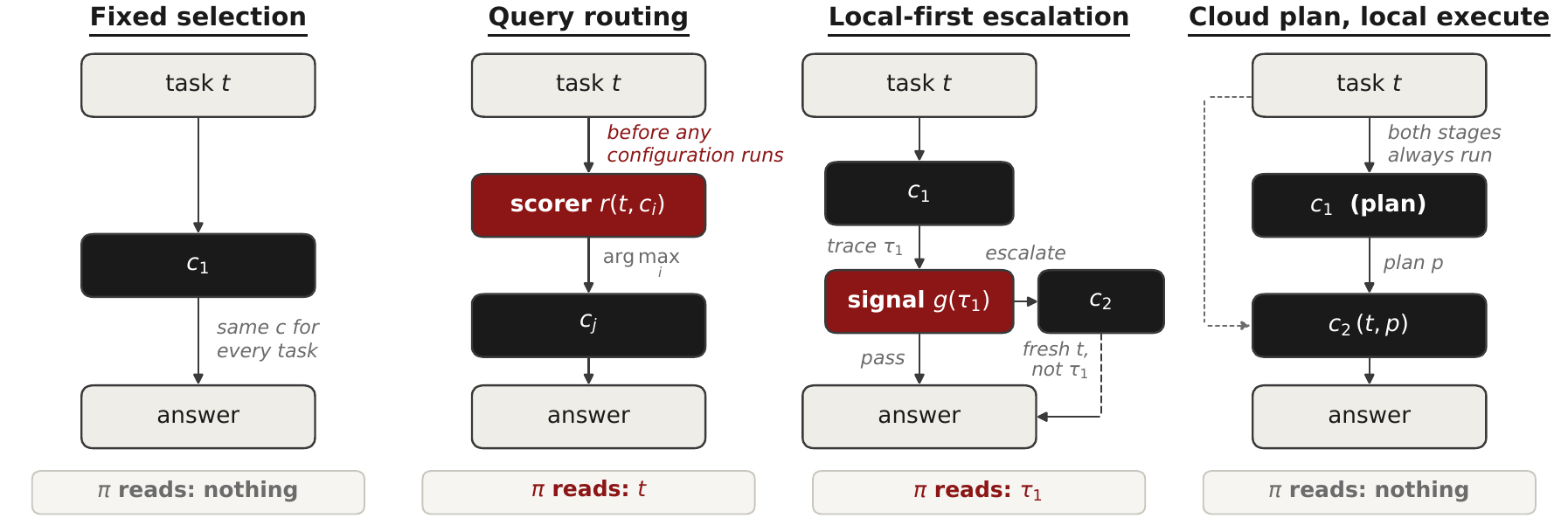}
    \caption{\textbf{The four orchestration policies differ in what $\pi$ is allowed to read, and when.} Panels are policy families over configurations $c=(m,w,h)$ of model, middleware, and machine. Query routing reads the prompt $t$ before anything runs; local-first escalation reads the cheapest configuration's trace $\tau_1$ and escalates only on a failure. Routing reads a prediction and escalation what happened, the distinction \S\ref{sec:signal} shows matters.}
    \label{fig:policies}
\end{figure}

Middleware is everything between a model and the machine it runs on: the engine that serves it, the kernels beneath that engine, the harness that drives it through a task, the strategy that decides which model runs when, and the inference-time strategies applied to each call. It is the layer a deployment can change without buying anything, and the layer the market does not sell as a product. Table~\ref{tab:middleware} gives the five categories we found consequential and states which we vary, and Figure~\ref{fig:policies} draws the orchestration strategies side by side.

\paragraph{Local-first escalation and the escalation signal.} This orchestration strategy carries most of our results, and the escalation signal is the mechanism that makes it work. Under \emph{local-first escalation}, a local model attempts every task in the benchmark. An \emph{escalation signal} then reads that model's own execution record, not what the task looked like beforehand, and only the tasks it is observed to fail are passed to a later stage. Every stage the strategy executes is charged, including the local attempt on tasks that escalate and the local work that escalation discards (\S\ref{sec:obj}). \S\ref{sec:signal} reports how often the signal fires, how far its decisions diverge from the outcomes a verifier would have given, and how it compares against signals that read the prompt instead.

\subsection{The Service-Level Agreement an Intelligence System Is Selected Against}
\label{sec:obj}

A deployment does not ask for the best Intelligence System. It asks for one that satisfies a \emph{service-level agreement}: a set of requirements that must all hold, and a single objective minimized among the Intelligence Systems that hold them. Some requirements bound a measured quantity, such as a minimum accuracy or a maximum cost, energy, or latency per task; others decide which parts of the plane are eligible at all, such as whether data may leave the premises. Accuracy, dollars, joules and latency are symmetric under this frame, each able to serve as either the objective or a requirement (Appendix~\ref{app:objectives} ranks six tiers under three of them), and the instance we instrument takes accuracy as the requirement and dollars or joules as the objective. Writing $\mathcal{T}$ for a benchmark's task set, $R_r(\pi, b)$ for the resource $r$ that Intelligence System $\pi$ consumes over every stage it executes under ownership basis $b$, and $A(\pi)$ for the fraction of $\mathcal{T}$ it solves,

\begin{equation}
\label{eq:objective}
\min_{\pi \,\in\, \Pi} \; R_r(\pi, b)
\qquad \text{subject to} \qquad
A(\pi) \,\ge\, \kappa ,
\end{equation}

over the set $\Pi$ of Intelligence Systems that hold the remaining requirements. Sweeping $\kappa$ traces the frontier summarized in \S\ref{sec:objectives}. Appendix~\ref{app:formal} states the policy families formally and gives two properties of this objective, that a plan is charged for every stage it executes and that ownership enters as a declared basis; Appendix~\ref{app:limits} gives the three terms of the agreement this paper does not instrument.

\subsection{Measurement Protocol}
\label{sec:measure}
Every Intelligence System is run end to end under a single profiling harness that records accuracy, energy, dollars, latency, and tokens for the same task attempts. Reporting all five from one instrument is what allows Intelligence per Joule (IPJ) and per Dollar (IPD), tasks solved per joule or per dollar, to be compared across systems; Appendix~\ref{app:measure} gives the full protocol.

\paragraph{Benchmarks.} \textbf{Terminal-Bench V2.1} \citep{terminalbench2026} is the primary workload, on which every composed plan is costed: \NTASKS\ curated tasks in which an agent completes software engineering, system administration, data processing, and security work through multiple model turns and tool calls, under Harbor's Terminus~2 harness with the protocol of the public leaderboard \citep{artificialanalysis}, over \KDEPTH\ independent runs of the full task set. \textbf{Terminal-Bench 4.0} \citep{terminalbench4}, \textbf{SWE-bench Verified} \citep{swebench,swebenchverified}, and \textbf{GAIA} \citep{gaia} are reported beside it.

\paragraph{Energy instrumentation.} We extend the measurement harness of \citet{ipw2025} from single-turn inference to multi-turn agentic execution: power is sampled at 50\,ms across every device the workload touches and integrated over each model call and tool call, and every joule figure is stated at the wall. Because a serving node runs many tasks at once, a task's joules are its share of the machine. We call a stage \emph{metered} on a run when its power trace was recorded on that same run.

\paragraph{Cost basis.} The \emph{marginal} basis prices measured joules at \$0.0871/kWh \citep{eia2026}, which is what a task costs on hardware already bought. The \emph{amortized} basis prices local wall-clock at \$4.29 per GPU-hour, the on-demand H200 rate \citep{gpupricing}, and a desk machine at its list price over \AmortYears\ years at \DutyPct\% duty, which is what the same task costs a deployment that must rent. Cloud dollars are provider list price.

\section{Experiments}
\label{sec:findings}

This section reports the results previewed in \S\ref{sec:intro}: what local-first Intelligence Systems cost against the strongest single models on TerminalBench~V2.1 and three further benchmarks (\S\ref{sec:envelope}), how ownership and the machine decide which system wins (\S\ref{sec:middleware}), and what the escalation signal reads (\S\ref{sec:signal}).

\subsection{On a Laptop, a Local-First Intelligence System Comes Within \texorpdfstring{\LFFABLEGAP}{5.1} Points of Claude Fable~5.1 at \texorpdfstring{\LFMULT}{53x} Lower Cost}
\label{sec:envelope}

\begin{table}[t]
\centering
\caption{\textbf{Local-to-cloud escalation comes within \LFFABLEGAP\ points of Fable~5.1 at \LFMULT\ lower cost.} Qwen3.8-27B $\rightarrow$ GLM-5.3 $\rightarrow$ GPT-6 Astra keeps \LFLOCALSHARE\ of tasks on a laptop and sends \LFCLOSEDSHARE\ to a closed-source provider (API). TerminalBench V2.1, \KDEPTH\ runs of all \NTASKS\ tasks, dollars per task on owned hardware; each $\rightarrow$ row escalates from Qwen3.8-27B on a 128\,GB MacBook Pro M5~Max. $\pm$ is the 95\% interval (Appendix~\ref{app:limits}); Fable~5.1, a published figure at maximum effort \citep{artificialanalysis}, carries none. Shaded: the local model alone, the headline, and the anchor.}
\label{tab:cascade}
\setlength{\tabcolsep}{3pt}
\begin{tabularx}{\textwidth}{>{\raggedright\arraybackslash}Xrrr>{\hspace{2pt}}r}
\toprule
\textbf{Intelligence System} & \textbf{Accuracy} & \textbf{\$/task} & \textbf{\begin{tabular}[b]{@{}r@{}}vs.\\ Fable~5.1\end{tabular}} & \textbf{Hardware}  \\
\midrule
\rowcolor{hlrow} Qwen3.8-27B & \CascAccBase{$\pm$\CascAccPMBase} & \textbf{\CascUSDBase} & \textbf{\CascMultBase} & Laptop \\
\dotline
$\rightarrow$ GLM-5.3 & \CascAccOpen{$\pm$\CascAccPMOpen} & \underline{\CascUSDOpen} & \underline{\CascMultOpen} & Laptop\,$\rightarrow$\,8$\times$H200 \\
$\rightarrow$ GPT-5.6-sol & \CascAccSol{$\pm$\CascAccPMSol} & \CascUSDSol & \CascMultSol & Laptop\,$\rightarrow$\,API \\
$\rightarrow$ GPT-6 Astra & \CascAccAstra{$\pm$\CascAccPMAstra} & \CascUSDAstra & \CascMultAstra & Laptop\,$\rightarrow$\,API \\
\dotline
\rowcolor{hlrow} Qwen3.8-27B\newline\hspace*{1em}$\rightarrow$ GLM-5.3 $\rightarrow$ GPT-6 Astra & \CascAccHead{$\pm$\CascAccPMHead} & \CascUSDHead & \CascMultHead & Laptop\,$\rightarrow$\,8$\times$H200\,$\rightarrow$\,API \\
Qwen3.8-Flash-Next\newline\hspace*{1em}$\rightarrow$ GLM-5.3 $\rightarrow$ GPT-6 Astra & \underline{\CascAccFlash}{$\pm$\CascAccPMFlash} & \CascUSDFlash & \CascMultFlash & 2$\times$H200\,$\rightarrow$\,8$\times$H200\,$\rightarrow$\,API \\
GLM-5.3 $\rightarrow$ GPT-6 Astra & \CascAccGLMAstra{$\pm$\CascAccPMGLMAstra} & \CascUSDGLMAstra & \CascMultGLMAstra & 8$\times$H200\,$\rightarrow$\,API \\
\midrule
GPT-6 Astra & \TBAstraTAcc\%{$\pm$\CascAccPMAstraT} & \TBAstraTUSD & \TBAstraTMult & API \\
\rowcolor{hlrow} Fable~5.1 & \textbf{\ANCHORACC} & \ANCHORUSD & 1$\times$ & API \\
\bottomrule
\end{tabularx}
\end{table}

\paragraph{A local model attempting every task first comes close to the frontier's accuracy for a fraction of its cost.} On TerminalBench V2.1 the Intelligence System \LFPLAN\ reaches \LFACC, averaged across \KDEPTH\ runs of Terminal Bench v2.1 at \$\LFUSD\ per task (Table~\ref{tab:cascade}; \S\ref{sec:obj}). The local stage keeps \LFLOCALSHARE\ of tasks on a 128\,GB MacBook Pro M5~Max laptop, GLM-5.3 on owned accelerators \TBHeadMid\%, and \LFCLOSEDSHARE\ reach GPT-6~Astra. That is \LFASTRAGAP\ points below GPT-6~Astra served alone (paired 95\% interval \LFASTRAGAPCI), which ties GPT-5.6-sol as the strongest single model we measure, at \LFCLOUDMULT\ lower cost than Astra and \LFSOLMULT\ lower cost than GPT-5.6-sol. Against the external Claude Fable~5.1 anchor of \ANCHORACC\ at \$\ANCHORUSD\ per task it costs \LFMULT\ fewer dollars (95\% interval \LFMULTCI) and lands \LFFABLEGAP\ points behind it, though the anchor lies inside the headline's 95\% interval of \LFACCCI; it is \LFFABLEFIVEGAP\ points above Claude Fable~5 \citep{artificialanalysis}, a difference inside that interval.

We choose the headline by one rule, \emph{local by default}: among Intelligence Systems whose first stage runs on a desk machine of Table~\ref{tab:mac}, it is the most accurate that is at least \RuleMinMult\ cheaper than the Fable~5.1 anchor on owned hardware, keeps at least \RuleMinLocal\ of tasks on the desk machine, and sends at most \RuleMaxClosed\ to a closed-source provider. The rule sets the escalation threshold, a recall of \RuleRecall\ at a false-escalation rate of \RuleFPR, and the laptop's build: Qwen3.8-27B at \HeadFormat\ with multi-token prediction, whose faster decoding loses fewer attempts to the time budget than its coarser format costs (Appendix~\ref{app:headline}). Qwen3.8-Flash-Next $\rightarrow$ GLM-5.3 $\rightarrow$ GPT-6~Astra scores higher for less in Table~\ref{tab:cascade} but is not the headline: at 180B parameters its first stage needs two datacenter GPUs.

These costs are on owned hardware; on rented hardware the same plan costs \$\LFUSDRENT\ per task, \LFMULTRENT\ below the anchor, and \RENTDOMPROSE\ more accurate and cheaper (Appendix~\ref{app:headline}). Figure~\ref{fig:taskflow} in Appendix~\ref{app:taskflow} follows every task through the headline system.

SWE-bench Verified repeats the TerminalBench~V2.1 result; GAIA and Terminal-Bench~4.0 do not (Table~\ref{tab:benchmarks}). GAIA's local failures complete with wrong answers rather than erroring or timing out, so the signal has little to read, and starting from GLM-5.3 on owned accelerators reaches \GAIAGLMFirstAcc\%, \GAIALFVsGLMFirst\ points above local-first. Terminal-Bench~4.0 marks a limit of today's local models: Qwen3.8-27B solves \TBFQwenAcc\% of its tasks, so that work should go past the device. An open-weight model on owned accelerators still moves much of it off closed-source providers: GLM-5.3 $\rightarrow$ GPT-6~Astra keeps \TBFGLMFirstNoClosed\% of tasks off them at Astra's accuracy, \TBFGLMFirstNinetyNoClosed\% at 90\% of it, and \TBFGLMFirstEightyNoClosed\% at 80\%, at \TBFGLMFirstMult\ to \TBFGLMFirstEightyMult\ below the Fable~5.1 anchor. Whether composing a local stage pays depends on how that stage fails on the workload (\S\ref{sec:signal}).

\begin{table}[t]
\centering
\caption{\textbf{Where failures are observable, local-first is \XBObsCostLo\ to \XBObsCostHi\ cheaper for \XBObsGapLo\ to \XBObsGapHi\ points lost.} Local-first is Qwen3.8-27B $\rightarrow$ GLM-5.3 $\rightarrow$ GPT-6 Astra and open-weight first is GLM-5.3 $\rightarrow$ GPT-6 Astra, both on the deployed signal; \emph{local} is Qwen3.8-27B alone. Dollars per task on owned hardware; n/a: Fable~5.1 publishes no SWE-bench Verified or GAIA result. On Terminal-Bench~4.0, open-weight first is also shown at 90\% and 80\% of GPT-6 Astra's accuracy.}
\label{tab:benchmarks}
\setlength{\tabcolsep}{3.5pt}
\begin{tabular}{@{}llrrrr@{}}
\toprule
\textbf{Benchmark} & \textbf{Intelligence System} & \textbf{Accuracy} & \textbf{\$/task} & \textbf{vs.\ Fable~5.1} & \textbf{To provider}  \\
\midrule
TerminalBench V2.1 & GPT-6 Astra alone & \textbf{\TBAstraTAcc\%} & \TBAstraTUSD & \TBAstraTMult & 100\% \\
{$n{=}\NTASKS$, local \TBROWLOCAL\%} & Local-first & \CascAccHead & \textbf{\CascUSDHead} & \textbf{\CascMultHead} & \textbf{\CascClosedHead} \\
 & Open-weight first & \underline{\CascAccGLMAstra} & \underline{\CascUSDGLMAstra} & \underline{\CascMultGLMAstra} & \underline{\CascClosedGLMAstra} \\
\midrule
SWE-bench Verified & Claude Opus~5 alone & \textbf{\SWEOpusTAcc\%} & \SWEOpusTUSD & n/a & 100\% \\
{$n{=}\SWETASKS$, local \SWELOCAL\%} & Local-first & \SWEHeadAcc\% & \textbf{\SWEHeadOwn} & n/a & \textbf{\SWEHeadClosed\%} \\
 & Open-weight first & \underline{\SWEGLMFirstAcc\%} & \underline{\SWEGLMFirstOwn} & n/a & \underline{\SWEGLMFirstClosed\%} \\
\midrule
GAIA & GPT-6 Astra alone & \underline{\GAIAAstraTAcc\%} & \GAIAAstraTUSD & n/a & 100\% \\
{$n{=}\GAIATASKS$, local \GAIALOCAL\%} & Local-first & \GAIALFAcc\% & \textbf{\GAIALFOwn} & n/a & \textbf{\GAIALFClosed\%} \\
 & Open-weight first & \textbf{\GAIAGLMFirstAcc\%} & \underline{\GAIAGLMFirstOwn} & n/a & \underline{\GAIAGLMFirstClosed\%} \\
\midrule
Terminal-Bench 4.0 & GPT-6 Astra alone & \underline{\TBFAstraTAcc\%} & \TBFAstraTUSD & \TBFAstraTMult & 100\% \\
{$n{=}\TBFOURTASKS$, local \TBFOURLOCAL\%} & Open-weight first & \textbf{\TBFGLMFirstAcc\%} & \TBFGLMFirstOwn & \TBFGLMFirstMult & \TBFGLMFirstClosed\% \\
 & \quad at 90\% of Astra & \TBFGLMFirstNinetyAcc\% & \underline{\TBFGLMFirstNinetyOwn} & \underline{\TBFGLMFirstNinetyMult} & \underline{\TBFGLMFirstNinetyClosed\%} \\
 & \quad at 80\% of Astra & \TBFGLMFirstEightyAcc\% & \textbf{\TBFGLMFirstEightyOwn} & \textbf{\TBFGLMFirstEightyMult} & \textbf{\TBFGLMFirstEightyClosed\%} \\
\bottomrule
\end{tabular}
\end{table}

\begin{figure}[t]
    \centering
    \includegraphics[width=0.95\textwidth]{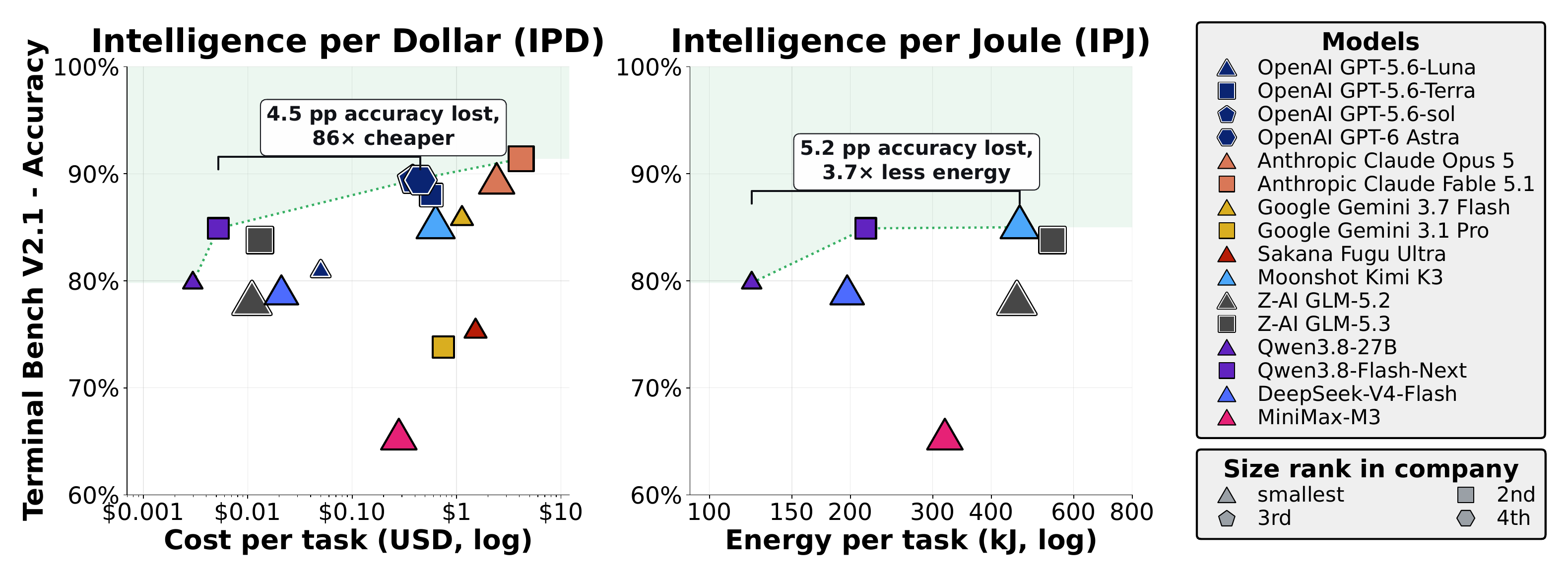}
    \caption{\textbf{Fixed systems spread far more in cost than in accuracy.} Accuracy against dollars per task (left, Claude Fable~5.1 included) and joules per task (right, open-weight tiers only, since closed-weight providers report no per-task energy). Color is the company; marker area is total parameters (open-weight) or output price (closed-weight), and the number of sides is its rank within the company. Self-served tiers pair leaderboard-protocol accuracy with the cost and energy of their serving configuration (Appendix~\ref{app:measure}). Tiers below 60\% are omitted, and Claude Opus~4.8, GPT-5.5, and Qwen3.6-27B removed for legibility (Appendix~\ref{app:excluded}).}
    \label{fig:ipd-ipj}
\end{figure}

In joules we can compare only the stages we serve ourselves. No provider discloses the energy of a stage it serves, so a composed system that escalates to a closed-weight model, the headline plan included, admits no end-to-end joule figure by construction (\S\ref{sec:measure}); we report that figure as undetermined, and make the comparison against GPT-6~Astra above in dollars, which need no disclosure. Among the stages we serve and meter, the headline's Qwen3.8-27B draws \QKJSOLVED\,kJ per solved task and GLM-5.3, the open-weight model it escalates to, \GLMKJSOLVED\,kJ, \LOCALJOULEMULT\ more, both at the wall, Qwen3.8-27B on the laptop and GLM-5.3 on eight H200s. The same weights on one H200 serving sixteen tasks, the configuration Figure~\ref{fig:ipd-ipj} plots, draw less, \GPUKJSOLVED\,kJ per solved task (Table~\ref{tab:mac}); the laptop's case is that the deployment owns it rather than renting it, so a task on it pays only for its electricity. Without a closed stage, Qwen3.8-27B $\rightarrow$ GLM-5.3 reaches \TBOpenAcc\% at \TBOpenKJ\,kJ per task, within \TBOpenBelowGLM\ points of GLM-5.3 served alone while keeping \TBOpenLocal\% of tasks on the laptop.

Matching a frontier model's accuracy is not the same as solving the same work: on \COVERONLYPLAN\ of task attempts the local-first system solves what GPT-6~Astra served alone misses, and on \COVERONLYASTRA\ the reverse (Appendix~\ref{app:headline}); Appendices~\ref{app:envelope} and~\ref{app:beyond} report what the output tokens a provider meters predict and how cloud, on-prem, and local tiers fail.

\paragraph{A local first stage is cheapest at \NLMTNEW\ of the \NLMTALL\ capability targets from \KAPPALOW\ to \KAPPAHIGH.}\label{sec:objectives} On TerminalBench~V2.1 and the owned basis, the Intelligence System that reaches a capability target from \KAPPALOW\ to \KAPPAHIGH\ for the fewest dollars starts from a local stage at every target from \KAPPALOW\ to \KAPPALOCALTOP; \LADDERNOTLOCALOWN; above a completion rate of \KAPPAOWNMAX\ no system with a local stage is cheapest. On the rented basis a local stage is cheapest at \NLMTRENTOF\ targets. Which system wins from \KAPPANOTLOCALFIRST\ up rests on machine and tier parameters we measure; Appendix~\ref{app:limits} gives how often each basis keeps a local stage across the range of the machine, format and GLM-5.3 serving parameters we measure. Which local models are available decides how far the structure reaches. With Qwen3.6-27B as the newest local model, at its leaderboard accuracy of \QWENSIXLBACC\%, a local first stage is cheapest at only \NLMTOLD\ of the \NLMTALL\ targets; with Qwen3.8-27B it is cheapest at \NLMTNEW.

\subsection{Owning the Hardware Keeps Work Local: At the Same Accuracy, Renting It Sends \texorpdfstring{\RentClosedX}{3.3x} More Tasks to a Closed-Source Provider}
\label{sec:middleware}

\paragraph{The cost basis changes which Intelligence System wins, not only what it costs.} Because the two bases price different quantities, they can pick different compositions for the same target. Among systems built on Qwen3.8-27B, at \TBHeadAcc\% the marginal basis selects Qwen3.8-27B $\rightarrow$ GLM-5.3 $\rightarrow$ GPT-6~Astra (\$\TBHeadOwn\ against \$\TBTwoAstraOwn), while the rented basis selects Qwen3.8-27B $\rightarrow$ GPT-6~Astra (\$\TBTwoAstraRent\ against \$\TBHeadRent), which sends \TBTwoAstraClosed\% of tasks to a closed-source provider instead of \TBHeadClosed\% (Table~\ref{tab:cascade}; Appendix~\ref{app:cost}). This is why every cost in this paper is reported on both bases, and why ownership is a declared input to the objective rather than a detail of the accounting (\S\ref{sec:obj}).

Owning the accelerator buys nothing unless the local stage can attempt the work: a slower machine loses more attempts to the per-task time budget. \DESKALLPHRASE\ draws more per task than the batched H200 (Table~\ref{tab:mac}); what they buy is ownership and data that stays on the desk (Appendix~\ref{app:desk}).

\begin{table}[t]
\centering
\caption{\textbf{\MACTABTITLE} Qwen3.8-27B at 4-bit on TerminalBench V2.1, energy at the wall, five runs of every task ($\pm$: 95\% interval, Appendix~\ref{app:limits}); the machines solve \MachAccMin\% to \MachAccMax\%. Shaded: the 48\,GB laptop and the 16-agent H200; Q4\_0 is the headline's first stage. $^{\ddagger}$Midpoint of the \$30{,}000 to \$40{,}000 H200 SXM street price, August 2026 \citep{jarvish200}.}
\label{tab:mac}
\setlength{\tabcolsep}{4pt}
\begin{tabular}{@{}lrrr@{}}
\toprule
\textbf{Machine} & \textbf{kJ/task} & \textbf{kJ/solved} & \textbf{Price (\$)}  \\
\midrule
\rowcolor{hlrow} MacBook Pro M4~Pro, 48\,GB, 1 agent & \underline{\DESKKJ}{$\pm$\MachMFourProKJPM} & \underline{\DESKKJSOLVED}{$\pm$\MachMFourProKJSolvedPM} & \textbf{2{,}399} \\
MacBook Pro M5~Max, 128\,GB, 1 agent & \MachMFiveMaxKJ{$\pm$\MachMFiveMaxKJPM} & \MachMFiveMaxKJSolved{$\pm$\MachMFiveMaxKJSolvedPM} & 6{,}699 \\
MacBook Pro M5~Max, 128\,GB, Q4\_0 with MTP, 1 agent & \MachMFiveMaxQZeroKJ{$\pm$\MachMFiveMaxQZeroKJPM} & \MachMFiveMaxQZeroKJSolved{$\pm$\MachMFiveMaxQZeroKJSolvedPM} & 6{,}699 \\
MacBook Pro M4~Max, 128\,GB, 1 agent & \MachMFourMaxKJ{$\pm$\MachMFourMaxKJPM} & \MachMFourMaxKJSolved{$\pm$\MachMFourMaxKJSolvedPM} & 4{,}699 \\
Mac Studio M3~Ultra, 96\,GB, 1 agent & \MachMThreeUltraKJ{$\pm$\MachMThreeUltraKJPM} & \MachMThreeUltraKJSolved{$\pm$\MachMThreeUltraKJSolvedPM} & 3{,}999 \\
DGX Spark GB10, 128\,GB, 1 agent & \MachSparkKJ{$\pm$\MachSparkKJPM} & \MachSparkKJSolved{$\pm$\MachSparkKJSolvedPM} & 4{,}699 \\
Strix Halo, 128\,GB, 1 agent & \MachStrixKJ{$\pm$\MachStrixKJPM} & \MachStrixKJSolved{$\pm$\MachStrixKJSolvedPM} & \underline{3{,}449} \\
\dotline
\rowcolor{hlrow} 1$\times$\mdl{H200}, 141\,GB, 16 concurrent agents & \textbf{\GPUKJ}{$\pm$\MachHBatchKJPM} & \textbf{\GPUKJSOLVED}{$\pm$\MachHBatchKJSolvedPM} & 35{,}000$^{\ddagger}$ \\
1$\times$\mdl{H200}, 141\,GB, 1 agent & \MachHOneKJ{$\pm$\MachHOneKJPM} & \MachHOneKJSolved{$\pm$\MachHOneKJSolvedPM} & 35{,}000$^{\ddagger}$ \\
\bottomrule
\end{tabular}
\end{table}

\subsection{What an Escalation Signal Reads Matters More Than How It Is Built: Execution Evidence Reaches \texorpdfstring{\GATEAUCTB}{0.884} AUC Where Prompt-Time Signals Reach \texorpdfstring{\GATEAUCPROMPTLO\ to \GATEAUCPROMPTHI}{0.42 to 0.55}}
\label{sec:signal}

\begin{table}[t]
\centering
\caption{\textbf{Escalation signals that read execution evidence reach \GATEAUCTB\ AUC; signals that read the prompt reach \GATEAUCPROMPTLO\ to \GATEAUCPROMPTHI, close to random.} AUC is the probability that a signal scores a randomly chosen failed attempt as more likely to fail than a randomly chosen solved one (0.5 is chance, 1.0 perfect), over completed attempts of the Qwen3.8-27B first stage; n/a: not run on that benchmark. The separation follows what a signal reads, not when it is computed. Appendix~\ref{app:middleware} gives the depth of these AUCs, the $^\ddagger$ row, and the predicate the costs in this section are charged under. Shaded: the judge the deployed signal uses. $^{\dagger}$Routers of \citet{routellm} and \citet{hybridllm}.}
\label{tab:signals}
\setlength{\tabcolsep}{4pt}
\begin{tabularx}{\textwidth}{>{\raggedright\arraybackslash}X l r r}
\toprule
\textbf{Signal} & \textbf{What it reads} & \textbf{TB V2.1} & \textbf{SWE-bench}  \\
\midrule
\rowcolor{hlrow} Trace / patch-evidence judge & execution evidence & \textbf{0.884} & \textbf{\SWEGATEAUC} \\
Hybrid (regression $\cup$ turn-verifier) & execution evidence & n/a & \underline{0.772} \\
Per-step process reward & execution evidence & \underline{0.773} & 0.598 \\
Regression check (broke a passing test) & execution evidence & n/a & 0.701 \\
Hazard / progress signal$^\ddagger$ & runtime trajectory & 0.654 & 0.653 \\
AutoMix self-verification \citep{automix} & model self-report & 0.596 & 0.648 \\
Trained solvability head & static prompt & 0.553 & n/a \\
FrugalGPT trained scorer \citep{frugalgpt} & model self-report & 0.550 & 0.501 \\
RouteLLM / Hybrid LLM$^{\dagger}$ & static prompt & 0.42 to 0.45 & 0.474 \\
\bottomrule
\end{tabularx}
\end{table}

The escalation signal behind every costed plan in this paper reads the local model's execution: whether the attempt errored or exhausted its time budget, and a judge over its trace that runs on the same laptop, so no trace leaves owned hardware before a task is escalated to a provider. On TerminalBench V2.1 the local stage fails \LOCALFAILS\ of its \ESCATTEMPTS\ graded attempts across \KDEPTH\ runs and the signal fires on \ESCFIRES; the two sets differ by \SYMDIFF\ attempts in both directions, and \DISCARDEDSOLVES\ of the escalations are attempts the local stage had in fact solved, whose work the plan discards and is still charged for (Table~\ref{tab:cascade}). Because the judge reads the trace rather than the verifier, it still misses some attempts that complete with a wrong answer; the signal separates solved from failed attempts over all \ESCATTEMPTS\ graded attempts at \GATEAUCTO\ AUC. Escalating the same number of randomly chosen tasks instead lowers accuracy by \ESCLIFTLO\ to \ESCLIFTHI\ points across the escalation targets of Table~\ref{tab:cascade}, and no draw in 2{,}000 per target matches the signal. On GAIA, whose local failures complete with wrong answers, the signal separates solved from failed attempts at \GAIASigDepAUC\ AUC and adds \GAIALFLift\ points over random escalation.

The strongest signal that reads a local model's execution record, a judge over the trace or patch, separates solved tasks from failed ones at \GATEAUCTB\ AUC on TerminalBench V2.1 and \GATEAUCSWE\ on SWE-bench Verified, both on the attempts that complete; signals that read the prompt before anything runs reach \GATEAUCPROMPTLO\ to \GATEAUCPROMPTHI\ on the same runs (Table~\ref{tab:signals}). The ordering holds across two benchmarks with different artifacts to inspect, which suggests it is a property of the signal rather than of either setting. Appendix~\ref{app:middleware} states the depth at which these AUCs are computed and gives a prior escalation grid.

What the judge adds shows when it is removed. Over all \ESCATTEMPTS\ of Qwen3.8-27B's graded attempts the judge alone separates solved from failed at \JUDGEAUCALL, and on the attempts that complete at \JUDGEAUCCOMP, because under a two-hour budget most of Qwen3.8-27B's failures complete rather than time out. Reading only errors and the time budget, the headline system reaches \JUDGEACC\ at \JUDGEMULT\ below the anchor; the judge adds \JUDGEGAIN\ points.

\section{Conclusion}
\label{sec:conclusion}

We price a completed agentic task across the models, middleware, and machines of the \emph{Intelligence Control Plane}, over \NTIERSSCORED\ model tiers on TerminalBench~V2.1 and three further benchmarks. Pricing the task changes which choice is cheapest: the same weights on the same silicon cost \OWNMULTLO\ to \OWNMULTHI$\times$ less owned than rented, and a solved-task denominator inverts the order of two accelerators (Appendices~\ref{app:cost} and~\ref{app:desk}). Composition moves the frontier: \LFPLAN\ comes within \LFASTRAGAP\ points of the strongest single model we measure at \LFCLOUDMULT\ lower cost and \LFMULT\ below the Claude Fable~5.1 anchor on owned hardware, with \LFLOCALSHARE\ of tasks on a laptop, because execution evidence separates solved from failed attempts at \GATEAUCTO\ AUC (\S\ref{sec:envelope}, \S\ref{sec:signal}). A local stage starts the cheapest system at \NLMTNEW\ of the \NLMTALL\ capability targets on owned hardware, and where local models fall short, as on Terminal-Bench~4.0, an open-weight model on owned accelerators still keeps much of the work off closed-source providers (\S\ref{sec:envelope}). The selectable unit is therefore a system chosen against declared requirements, not a model read off a ranking; Appendix~\ref{app:discussion} gives the limitations.

\section*{Reproducibility Statement}

The measurement protocol is summarized in \S\ref{sec:measure} and specified in Appendix~\ref{app:space}: the benchmarks and their task counts, the sampling depth and the per-field cost and energy provenance, the two cost bases and the rate applied to each, and the energy attribution path from device sampling through per-action windows to the divisor used for concurrently served queries. Appendix~\ref{app:attribution} gives the attribution in full, Appendix~\ref{app:cost} the cost bases, and Appendix~\ref{app:prov} the per-tier provenance, including which cells pair accuracy and energy from the same campaign and which do not. Appendices~\ref{app:discussion} and~\ref{app:limits} record where each stated limitation is visible in the artifacts; Appendix~\ref{app:limits} also sizes the optimism of selecting the headline on the tasks it is reported on. Every configuration is identified by model checkpoint, serving engine and flags, harness, and accelerator allocation, which Appendix~\ref{app:space} enumerates; Table~\ref{tab:serving} documents three serving flags that materially change results and must be matched to reproduce them. On release we will publish the per-task outcome, cost, token, and latency vectors for every tier, the raw power traces, and the scripts that derive every figure and table in this paper from them.

\section*{Acknowledgements}

We thank the Scaling Intelligence Lab and Hazy Lab for constructive feedback on this paper. We are especially grateful to Snorkel AI for its feedback and for providing the materials and input that made this research possible. At Snorkel AI, we thank Ramya Ramakrishnan, Vincent Sunn Chen, Srikar Kodati, Amanda Dsouza, and Paroma Varma. We also thank researchers Yasa Baig, Rishi Bommasani, Catherine Dong, Yuzhen Mao, and Shayan Talaei for their feedback. We thank Vast AI, Modal, the Laude Institute, Google Cloud Platform, IBM Research, and Stanford HAI for providing compute resources that enabled our experiments. We also gratefully acknowledge the support of NSF under Nos.\ CCF2247015 (Hardware-Aware) and 2522743 (AIMing); DARPA under No.\ HR00112520038 (Fallingwater); NSTXL under No.\ N00164-23-9-G057-01 (Energy-Efficient AI Hardware); ONR under No.\ N000142312633 (Deep Signal Processing); Stanford HAI under No.\ 345077 (Evo); Google DeepMind; Google Research; Google Cloud; NXP, Xilinx, LETI-CEA, Intel, IBM (Code Generation), Microsoft, NEC, Toshiba, TSMC, ARM, Hitachi, BASF, Accenture, Ericsson, Qualcomm, Analog Devices, Salesforce, Total, Lightspeed Venture Partners, the Laude Institute, Prime Intellect, Anthropic, the HAI-GCP Cloud Credits for Research program, the Stanford Data Science Initiative (SDSI), Knight-Hennessy Scholarship, JP Morgan AI/ML Fellowship, Stanford EDGE Fellowship, GEM Fellowship, and members of the Stanford DAWN project: Meta, Google, and VMWare; and members of the Stanford SEAMS project: IBM and Felicis Ventures. We also gratefully acknowledge computing resources provided by Stanford's Marlowe Computing Instrument. The U.S.\ Government is authorized to reproduce and distribute reprints for Governmental purposes notwithstanding any copyright notation thereon. Any opinions, findings, and conclusions or recommendations expressed in this material are those of the authors and do not necessarily reflect the views, policies, or endorsements, either expressed or implied, of NSF, ONR, DARPA, or the U.S.\ Government.

\appendix

\section{Related Work}
\label{app:related}

Each body of work below reports a different unit: accuracy on a benchmark, dollars per token, throughput, or joules per forward pass. All of them minimize a resource against a capability target across models, middleware, and machines, and they differ mainly in which of those three each holds fixed. Each has studied its piece of the deployment problem well. None has measured the whole stack end to end, and none reports what a completed agentic task costs in energy.

\paragraph{Agentic benchmarks.} SWE-bench \citep{swebench} scores repository-level patches. GAIA \citep{gaia} covers multi-step assistant tasks, $\tau$-bench \citep{taubench} tool-and-user interaction, and Terminal-Bench \citep{terminalbench2026} long-horizon terminal work. Preference leaderboards rank models by human votes \citep{chatbotarena}. Cost has begun to appear alongside capability: the Terminal-Bench leaderboard reports dollars and tokens per task next to its resolution rate \citep{terminalbench2026,artificialanalysis}. Energy has not. A system that reaches a given score by drawing a hundred times the joules is therefore indistinguishable from one that does not. \textbf{We add the missing column, and report the others jointly.} Every configuration here is scored on accuracy, and on dollars, joules, latency and tokens wherever each is recorded, under one profiling harness (\S\ref{sec:space}), which is what makes Figure~\ref{fig:ipd-ipj} a frontier rather than a ranking.

\paragraph{Multi-LM systems.} One family of multi-LM systems selects among models. FrugalGPT \citep{frugalgpt} sequences models by ascending cost and stops when a trained scorer accepts an answer. RouteLLM \citep{routellm} predicts from the prompt which of two tiers should serve a request, and RouterDC \citep{routerdc} learns that assignment contrastively. CALM \citep{calm} exits early within a generation on a confidence signal. Commercial gateways apply prompt-time routing in production \citep{openrouter}, and benchmarks exist for the paradigm \citep{routerbench,routereval}. Pandora's Router \citep{pandorarouter} goes furthest in our direction: it treats the quality estimate itself as a purchasable good and applies Pandora's Box to decide, per specialist and per input, whether a cheap noisy estimator or an expensive accurate one is worth querying. What it buys is still a \emph{prediction} of value, however, priced before the work is done; local-first escalation instead spends the cheapest configuration and reads what actually happened.

Cascades already defer \emph{after} generation \citep{routingsurvey}, and execution evidence is already read within a tier, to repair code and to retry on environment feedback \citep{reflexion,selfdebug}; neither is read \emph{across} tiers to decide whether the next attempt is worth making elsewhere, with the resources that decision spends accounted for. A second family of multi-LM systems composes models instead of choosing between them. The compound AI systems view names this shift from single models to systems of model calls, retrievers, and tools \citep{zaharia2024compound}: DSPy optimizes the prompts and weights of such pipelines \citep{khattab2023dspy}, and \citet{chen2024morecalls} show that accuracy can first rise and then fall as a compound system makes more calls. Each optimizes how models are combined while treating every model as an endpoint, so where it runs and how it is served are not part of what is selected or measured, whereas an Intelligence System selects and measures the model, the middleware, and the machine together. Sakana Fugu \citep{fugu} devises an agentic scaffold per query. ToolOrchestra \citep{toolorchestra} and Conductor \citep{conductor} coordinate heterogeneous tool-using agents. A third family of multi-LM systems divides labor across tiers. Minions \citep{minions} has a cloud model supervise while an on-device model reads. Advisor Models \citep{advisormodels} trains a small model to steer a black-box one. OpenJarvis \citep{openjarvis} decomposes a personal AI stack into typed primitives so that prompts, tools, memory, and runtime can be optimized jointly.

These families differ in when their signal is available, and the difference is narrower than it looks. FrugalGPT and AutoMix both defer \emph{after} generation \citep{frugalgpt,automix}; RouteLLM, RouterDC, and commercial gateways decide before anything runs \citep{routellm,routerdc,openrouter}. FrugalGPT, AutoMix, RouteLLM, and Hybrid LLM \citep{hybridllm} are the baselines we measure against in \S\ref{sec:signal}. What none of them reads is what the work did to the environment: where a signal is computed after generation, it is still derived from the model's own output, a confidence score, a self-verification, or a token probability. Hardware is held fixed throughout, so none reports energy and none prices the machine a task runs on. \textbf{We vary both.} Agentic execution makes a local attempt nearly free and leaves an execution trace. Table~\ref{tab:signals} therefore ranks escalation signals by what they read rather than when they fire, and prompt-only prediction is close to random on the attempts that decide a local-first system's accuracy.

\paragraph{Objective-driven serving.} Serving systems already select configurations against a declared objective, but each fixes the coordinate that decides ours. Clipper composes models behind one prediction API at fixed hardware \citep{clipper}. MArk minimizes dollars under a latency SLO for a fixed model \citep{mark}. INFaaS selects among variants of developer-registered trained models against accuracy profiles calibrated offline \citep{infaas}. Cocktail votes models in parallel to a target accuracy \citep{cocktail}. DynamoLLM reconfigures a cluster for energy under latency SLOs at a fixed model, as load and the request mix shift \citep{dynamollm}. M\'elange packs a fixed model onto heterogeneous accelerators for a request-rate profile \citep{melange}, and $\mu$-Serve scales GPU frequency beneath one \citep{museerve}. Cascades appear here too: Tabi re-routes on calibrated confidence inside a serving system \citep{tabi}, and CascadeServe precomputes cascade configurations offline and adapts them to load \citep{cascadeserve}; FrugalML is the budget-constrained ancestor of both \citep{frugalml}. Each optimizes the next request at a capability supplied to it, so none can express that a task has failed and the next joules should go to a different model. \textbf{We optimize the whole workload against a capability target we declare rather than predict.} A task here is solved or not solved by an external verifier, a failed attempt is a charged input, and the configuration space spans models, middleware, and machines at once (\S\ref{sec:space}).

\paragraph{Inference engines.} Serving systems change the cost of running a fixed model through paged attention, continuous batching, prefix reuse, and structured decoding \citep{vllm,sglang}, and consumer-hardware engines \citep{llamacpp,ollama,powerinfer} and the kernel libraries beneath them \citep{triton,thunderkittens,hipkittens,cutlass,tilelang} extend the same layer downward. Inference-time methods sit here too but spend compute rather than saving it \citep{monkeys,weaver,llmverifier,s1,speculativedecoding,archon}. Serving benchmarks have begun to target the agentic regime directly: InferenceX~v3 (formerly InferenceMAX) \citep{inferencemaxv3} drives multi-turn traces across four engines and two vendors, reporting throughput, latency, and performance per dollar. All of these are evaluated at fixed compute, not on dollars and joules per completed task, and a synthetic trace is never scored for whether the task finished. \textbf{We change the denominator to a completed task.} We hold the engine fixed at vLLM on every datacenter accelerator we serve (Appendix~\ref{app:layers}), so \S\ref{sec:envelope} can attribute its gains to the strategy rather than to the serving stack beneath it.

\paragraph{Inference energy.} \citet{strubell2019} estimate the energy and carbon cost of training NLP models; \citet{samsi2023} benchmark LLM inference energy across hardware and \citet{fernandez2025} extend this to efficiency optimizations. Reporting standards have been proposed \citep{henderson2020,schwartz2020greenai}, training energy optimized \citep{zeus2023}, and serving measurement standardized, with MLPerf Power adding energy across 60 systems \citep{mlperfinference,mlperfpower}. \citet{googlescale2025} instrument a production fleet end to end, including host energy, idle capacity, and datacenter overhead, and report 0.24\,Wh for a median text prompt. Intelligence per Watt \citep{ipw2025} measures accuracy per unit power across models and accelerators. At datacenter scale, energy accounting \citep{masanet2020,patterson2021} and warehouse-scale design \citep{barroso2018} attribute operator cost to energy and to the amortized financing of the machines that consume it.

Each of these measures a single inference or an aggregate fleet. \textbf{We measure a task in its entirety.} A task is not one forward pass. Completing one takes many forward passes across many turns, the shell and tool calls that run between them, and the host and accelerator time those calls occupy. What gets scored is all of the artifacts required for completion: text, files on disk, repository state, and any other component of the response. Per-forward-pass analysis cannot separate model time from tool time, and cannot be summed without knowing how many turns a task requires. Appendix~\ref{app:attribution} describes how energy is attributed to a task, and Table~\ref{tab:provenance} reports the consequence: joules per task depend on hardware allocation and on how many tasks share the node, not on model size alone.

\section{Extended Methods}
\label{app:space}
This appendix expands \S\ref{sec:space}, one group of subsections per axis and per protocol element: \S\ref{app:mdl} the \textbf{models}, \S\ref{app:layers} the \textbf{middleware}, \S\ref{app:mach} the \textbf{machines}, \S\ref{app:formal} the agreement and the objective of \S\ref{sec:obj}, and \S\ref{app:measure} to \S\ref{app:prov} the measurement protocol of \S\ref{sec:measure}.

The full product is far too large to sweep exhaustively, so we sweep models and orchestration strategies over the plan space of Appendix~\ref{app:limits}, up to three stages deep, and sample harnesses and machines at a fixed model where the comparison is informative.

\subsection{Models}
\label{app:mdl}
\paragraph{The model axis.}\label{sec:models}
A model enters the Intelligence Control Plane as a set of weights or as an endpoint, and the difference decides what a deployment can see, configure, and measure. An open-weight tier exposes its weights, its serving configuration, its precision, and the accelerator it runs on; a closed-weight tier exposes an endpoint and a posted price, and nothing beneath either. We score \NTIERSSCORED\ tiers across the two classes.

The axes are coupled in one direction: a model's memory footprint sets a floor on the accelerators that can serve it, so a 744B model forecloses every workstation in Table~\ref{tab:machines} while a 27B model is admissible on all four machine classes. An Intelligence System is therefore a selection across axes rather than three independent choices.

\paragraph{The \NTIERSENUMWORD\ model tiers.}\label{app:tiers}
Table~\ref{tab:tiers} lists every tier we enumerate, with the class of hardware it requires, its scale, and its source.

\begin{table}[t]
\centering
\caption{\textbf{The \NTIERSENUM\ tiers, grouped by the class of hardware each requires.} Open-weight local tiers fit the 128\,GB unified memory of a desk-class machine a practitioner owns. Open-weight on-prem tiers need datacenter accelerators. Closed-weight cloud tiers are reachable only through a provider API and admit no energy measurement. Shaded rows are the three tiers of the headline Intelligence System.}
\label{tab:tiers}
\setlength{\tabcolsep}{4pt}
\begin{tabularx}{\textwidth}{l l l >{\raggedright\arraybackslash}X}
\toprule
\textbf{Tier} & \textbf{Group} & \textbf{Scale} & \textbf{Source}  \\
\midrule
Gemma-4-26B-A4B      & open-weight local & 26B total / 4B active   & \citep{gemma4a4b} \\
Qwen3.6-27B          & open-weight local & 27B dense               & \citep{qwen36} \\
\rowcolor{hlrow} Qwen3.8-27B          & open-weight local & 27B dense               & \citep{qwen38} \\
Gemma-4-31B          & open-weight local & 31B dense               & \citep{gemma4} \\
\dotline
Qwen3.5-122B-A10B    & open-weight on-prem & 122B total / 10B active & \citep{qwen35122b} \\
Qwen3.8-Flash-Next   & open-weight on-prem & 180B total / 6B active  & \citep{qwen38flashnext} \\
DeepSeek-V4-Flash & open-weight on-prem & 284B                    & \citep{deepseekv4flash} \\
MiniMax-M3           & open-weight on-prem & 428B total / 23B active & \citep{minimaxm3} \\
GLM-5.2              & open-weight on-prem & 744B total / 40B active & \citep{glm52,glm5} \\
\rowcolor{hlrow} GLM-5.3              & open-weight on-prem & 744B total / 40B active & \citep{glm53,glm5} \\
Kimi~K3 & open-weight on-prem & 2.8T total / 104B active& \citep{kimik3} \\
\dotline
\rowcolor{hlrow} GPT-6 Astra          & closed-weight cloud & undisclosed             & \citep{gptsixastra} \\
GPT-5.6-sol          & closed-weight cloud & undisclosed             & \citep{gpt56} \\
GPT-5.6-Terra        & closed-weight cloud & undisclosed             & \citep{gpt56} \\
GPT-5.6-Luna         & closed-weight cloud & undisclosed             & \citep{gpt56} \\
GPT-5.5              & closed-weight cloud & undisclosed             & \citep{openaipricing} \\
Opus~5               & closed-weight cloud & undisclosed             & \citep{anthropicpricing} \\
Opus~4.8             & closed-weight cloud & undisclosed             & \citep{anthropicpricing} \\
Gemini~3.7~Flash     & closed-weight cloud & undisclosed             & \citep{gemini37flash} \\
Gemini~3.1~Pro       & closed-weight cloud & undisclosed             & \citep{gemini31pro} \\
Sakana Fugu Ultra    & closed-weight cloud & undisclosed             & \citep{fugu} \\
\bottomrule
\end{tabularx}
\end{table}

\paragraph{Tiers excluded from the figures.}\label{app:excluded}
Tiers below 60\% accuracy on TerminalBench~V2.1 are omitted from Figure~\ref{fig:ipd-ipj} to keep the frontier legible; they are dominated at every price. Gemma-4-31B, Qwen3.5-122B-A10B, and Gemma-4-26B-A4B fall in this range. Claude Opus~4.8, GPT-5.5, and Qwen3.6-27B clear it and are removed for legibility; Qwen3.6-27B clears it at its leaderboard accuracy of \QWENSIXLBACC\%, not at the \TBLOCALPCT\% of our earlier campaigns (Tables~\ref{tab:provenance} and~\ref{tab:objectives}).

\subsection{Middleware}
\label{app:layers}

\begin{table}[t]
\centering
\caption{\textbf{Of the five middleware categories, we vary the orchestration strategy and hold the other four fixed.} Holding the engine at vLLM moves energy per token by \ENGGAPPCT\%, against the \JSPANMEASURED$\times$ in energy per task separating the tiers we measure; Appendix~\ref{app:beyond} gives what one serving flag costs an on-prem tier.}
\label{tab:middleware}
\setlength{\tabcolsep}{4pt}
\begin{tabularx}{\textwidth}{@{}l >{\raggedright\arraybackslash}X >{\raggedright\arraybackslash}p{0.27\textwidth}@{}}
\toprule
\textbf{Category} & \textbf{Examples} & \textbf{In this study}  \\
\midrule
\textit{inference engine}         & vLLM, SGLang, llama.cpp, MLX & fixed: vLLM on datacenter accelerators \\
\textit{kernels}                  & ThunderKittens, Triton, CUTLASS, TileLang & fixed: engine default \\
\textit{agentic harness}          & Terminus~2, OpenHands, mini-swe-agent, Codex CLI & per benchmark: Terminus~2, OpenHands \\
\textit{orchestration strategy}   & fixed selection, query routing, local-first escalation, cloud-plan/local-execute & \textbf{varied} \\
\textit{inference-time strategy}  & verification, repeated sampling, speculative decoding & fixed: none applied \\
\bottomrule
\end{tabularx}
\end{table}

\begin{itemize}
    \item \textbf{Inference engine (held fixed).} Every open-weight tier we serve on datacenter accelerators runs on vLLM \citep{vllm}, whether we own or rent them; the desk-class machines of Table~\ref{tab:mac} run llama.cpp, or vLLM on DGX Spark, and provider-served tiers run whatever engine the provider operates. We fix the engine because it is the least consequential of the three layers listed here for the quantities we report, and we measure this rather than assume it. Serving Qwen3.6-27B on one H200 under both engines on the same node, vLLM draws 5.611\,J per output token at 89.19 tokens per second and SGLang 5.925\,J at 79.80, a \ENGGAPPCT\% gap in energy per token. The tiers we measure span \JSPANMEASURED$\times$ in energy per task and \ACCSPANPP\,pp in accuracy, so the engine is roughly two orders of magnitude less consequential than the layers we do vary. We do not claim a ranking among engines \citep{sglang,llamacpp,ollama} or among the kernel libraries and GPU domain-specific languages beneath them \citep{triton,thunderkittens,hipkittens,cutlass,tilelang}.
    \item \textbf{Agentic harness (fixed per benchmark, alternatives tested).} Each harness supplies a control loop, a context-management policy, and a tool surface over the same task, and the same model scores differently under different harnesses. We test three open-source harnesses selected for their standing on the Terminal-Bench leaderboard: Terminus~2 \citep{terminalbench2026}, the neutral scaffold the leaderboard uses for model-to-model comparison; OpenHands \citep{openhands}, which gives the agent a sandboxed shell, editor, and browser; and Codex CLI \citep{codexcli}, a terminal-native agent.
    \item \textbf{Orchestration policy (varied).} The policy decides which configurations run on a task and in what order, and the four families differ only in what it is allowed to read: nothing (\emph{fixed selection}), the prompt (\emph{query routing} \citep{routellm,openrouter}), the execution trace of a first attempt (\emph{local-first escalation} \citep{frugalgpt}), or a plan emitted by a first stage (\emph{cloud plan, local execute} \citep{minions}). Appendix~\ref{app:formal} states each formally and Figure~\ref{fig:policies} draws them.
\end{itemize}

\subsection{Machines}
\label{app:mach}
\paragraph{The machine axis.}\label{sec:machines}
The machines axis decides two things a deployment usually treats as separate: what an outcome costs, and whether its energy can be observed at all. Both follow from ownership rather than from the silicon. Table~\ref{tab:machines} gives the four classes.

The four classes are not a ranking. A workstation and a rented datacenter accelerator may run the same weights at the same precision and, given the time, return the same answers; what separates them is how fast they finish, who pays for idle time, who can read the power draw, and whether data leaves the premises. \S\ref{sec:obj} states how ownership enters the selection.

\begin{table}[t]
\centering
\caption{\textbf{Ownership, not silicon, decides whether a completed outcome's energy can be observed.} Behind a closed provider no outside party can obtain it, a limit of disclosure rather than of instrumentation. Hardware families span NVIDIA, AMD, Apple and Google.}
\label{tab:machines}
\setlength{\tabcolsep}{4pt}
\begin{tabularx}{\textwidth}{@{}l l >{\raggedright\arraybackslash}p{0.20\textwidth} >{\raggedright\arraybackslash}X@{}}
\toprule
\textbf{Class} & \textbf{Ownership} & \textbf{Energy} & \textbf{Examples in this study}  \\
\midrule
\textit{local workstation}  & owned & measured directly
  & \mdl{DGX~Spark GB10}, \SPARKMEM\,GB unified \citep{dgxspark}; \mdl{Apple M4/M5~Max} \citep{applem4,applem5}; \mdl{AMD Strix Halo} \citep{amdstrixhalo} \\
\dotline
\textit{on-prem datacenter}  & owned & measured directly
  & 1$\times$ to 8$\times$ \mdl{H200} \citep{nvidiah200}, \mdl{H100} \citep{nvidiah100}, \mdl{A100} \citep{nvidiaa100}, \mdl{B200} \citep{nvidiab200}, \mdl{MI350X} \citep{amdmi350x} \\
\dotline
\textit{cloud datacenter}  & rented & measurable if the provider meters it & rented H200 nodes \\
\dotline
\textit{closed provider}  & rented (API) & unknowable outside the provider & OpenAI, Anthropic and Google endpoints \\
\bottomrule
\end{tabularx}
\end{table}

Allocation size is varied within each class because a model's memory footprint sets a floor on how many accelerators it requires (\S\ref{sec:models}).

\subsection{Configurations, policies, and the objective}
\label{app:formal}
\paragraph{Two details of the objective.} A plan is charged for every stage it executes, including stages spent on tasks it ultimately fails and local work that escalation throws away, so no system is rewarded for giving up early. And ownership enters as the declared basis $b$ rather than as an accounting choice made afterwards, because the two bases price different quantities and can rank the same two systems differently (\S\ref{sec:measure}).

\paragraph{Configurations and policies.} Write $c=(m,w,h)$ for a single \emph{configuration}: a model $m$, a middleware setting $w$, and a machine $h$. An Intelligence System is a pair $(\mathcal{C},\pi)$, where $\mathcal{C}$ is a set of configurations and $\pi$ is a policy mapping a task $t$ to an ordered sequence of configurations drawn from $\mathcal{C}$; Eq.~\ref{eq:objective} writes $\pi$ for the whole system, leaving $\mathcal{C}$ implicit. We call a system \emph{fixed} when $|\mathcal{C}|=1$, so that every task is served by the same configuration, and \emph{composed} when $|\mathcal{C}|>1$. The strategies we vary are policies over $\mathcal{C}$, and they differ in what $\pi$ is allowed to read:

\begin{itemize}
    \item \emph{Fixed selection}: $\pi(t)=\langle c\rangle$ for a single $c$, independent of $t$. This is the baseline every leaderboard reports.
    \item \emph{Query routing}: $\pi(t)=\langle c_{j}\rangle$ with $j=\arg\max_{i} r(t,c_i)$, where the scorer $r$ reads the prompt $t$ alone and is evaluated \emph{before} any configuration runs \citep{routellm,openrouter}.
    \item \emph{Local-first escalation}: $\pi(t)=\langle c_1\rangle$ if $g(\tau_1)=0$, and $\langle c_1,c_2\rangle$ otherwise, where $\tau_1$ is the execution trace produced by running $c_1$ on $t$ and $g$ is an escalation signal reading that trace \citep{frugalgpt}. The escalated stage receives $t$ on a clean context, not $\tau_1$. A timeout is the cheapest such signal; \S\ref{sec:signal} compares richer ones.
    \item \emph{Cloud plan, local execute}: $\pi(t)=\langle c_1,c_2\rangle$ always, with a data dependency between stages: $c_1$ emits a plan $p$ and $c_2$ executes conditioned on $(t,p)$ \citep{minions}.
\end{itemize}
These four are not the space of policies, only the subset we define; we cost fixed selection and local-first escalation, and Table~\ref{tab:signals} scores the prompt-time signals query routing would use. We select these four because each is defined purely by what $\pi$ is allowed to read and when, so each applies unchanged to any set of configurations $\mathcal{C}$, on any benchmark. Together they also span the design axis that matters here, from observing nothing about execution to observing a full trace.

\paragraph{Why local and on-prem configurations are first-stage only.} We admit the \NLOCALFIRST\ self-served configurations of the plan space only as first stages, GLM-5.3 excepted. All but GLM-5.3 carry one mean cost for the tier rather than a cost per task, and a continuation stage sees only the tasks an earlier stage escalated, which are the hard ones, so a tier mean would undercharge it (Appendix~\ref{app:headline}). GLM-5.3's graded runs record when each attempt started and finished, so Appendix~\ref{app:headline} also prices it per attempt as a middle stage, which is the role it plays in the headline.

\paragraph{The frontier and the two bases.} The basis enters the feasible set of Eq.~\ref{eq:objective} as well as its objective, because a plan whose cost is determined on one basis need not be determined on the other. Joules are determined only for plans whose every stage we serve and meter ourselves, so we report no joule frontier.

\paragraph{The ratio objective is degenerate.} Proposition~\ref{prop:degeneracy} states the degeneracy of the ratio form that \S\ref{sec:intro} refers to, and Table~\ref{tab:degeneracy} gives the two plans it selects on these measurements.

\begin{proposition}[Abandonment dominates under a ratio]
\label{prop:degeneracy}
Fix a workload $\mathcal{T}$ and a plan with per-task resource $c_i>0$ and outcome $s_i\in[0,1]$. For $D\subseteq\mathcal{T}$ let $\pi_D$ execute the plan on $D$ and decline every task outside $D$ at zero resource, so that $\mathrm{IPD}(\pi_D)=\sum_{i\in D}s_i\big/\sum_{i\in D}c_i$. Then
\begin{enumerate}
\item[(i)] for any task $j$ with $s_j=0$, $\;\mathrm{IPD}(\pi_{\mathcal{T}\setminus\{j\}})>\mathrm{IPD}(\pi_{\mathcal{T}})$ while $A(\pi_{\mathcal{T}\setminus\{j\}})=A(\pi_{\mathcal{T}})$; and
\item[(ii)] $\mathrm{IPD}(\pi_D)$ is maximized by a singleton $D=\{\arg\max_i s_i/c_i\}$, at which $A(\pi_D)=s_{\max}/N$.
\end{enumerate}
\end{proposition}

\begin{proof}
For (i), declining $j$ leaves $\sum_{i\in D}s_i$ unchanged and reduces $\sum_{i\in D}c_i$ by $c_j>0$. For (ii), $\sum_{i\in D}s_i/\sum_{i\in D}c_i$ is a weighted mean of the per-task rates $\{s_i/c_i\}_{i\in D}$ with weights $c_i/\sum_{i\in D}c_i$, and a weighted mean does not exceed its largest element, with equality when $D$ retains only maximizers of $s_i/c_i$.
\end{proof}

\begin{remark}
The argument holds verbatim for $\mathrm{IPJ}$ with joules in place of dollars, and it does not require a plan to be able to decline. Even over plans that attempt every task, the ratio ranks by the rate at which resources buy completions, so it prefers a cheap plan that finishes little to a dearer plan that finishes the workload.
\end{remark}

\begin{table}[t]
\centering
\caption{\textbf{The ratio form ranks a plan that fails \RATIOWINOWNFAILED\ of \NTASKS\ tasks above a plan that solves \COMPCLEARED\ by \IPDRATIOOWN$\times$ on the owned basis, and a plan that fails \RATIOWINRENTFAILED\ above it by \IPDRATIORENT$\times$ on the rented basis.} On each basis, the maximizer of the ratio form over the priced plans of $\Pi$, then \COMPPLAN. \emph{Tasks per \$} is $|\mathcal{S}(\pi)|/R_\$(\pi,b)$ over the whole workload, not per attempted task, and \emph{Factor} the ratio of the two unrounded figures within a basis. Rows are drawn from the earlier frontier's \NDETERMINATE\ plans whose per-task outcomes pair at their tiers' depth of record, which predates the plan space of Appendix~\ref{app:limits}.}
\label{tab:degeneracy}
\setlength{\tabcolsep}{4pt}
\begin{tabular}{@{}l>{\raggedright\arraybackslash}p{0.28\textwidth}rrr@{}}
\toprule
\textbf{Ownership basis} & \textbf{Plan} & \textbf{Solved of $\NTASKS$} & \textbf{Tasks per \$} & \textbf{Factor}  \\
\midrule
\textit{Owning (marginal)}    & \RATIOWINOWN  & \RATIOWINOWNCLEARED  & \IPDWINOWN  & \IPDRATIOOWN$\times$ \\
\textit{Owning (marginal)}    & \COMPPLAN     & \COMPCLEARED         & \IPDCOMP    & reference \\
\textit{Renting (amortized)}  & \RATIOWINRENT & \RATIOWINRENTCLEARED & \IPDWINRENT & \IPDRATIORENT$\times$ \\
\textit{Renting (amortized)}  & \COMPPLAN     & \COMPCLEARED         & \IPDCOMP    & reference \\
\bottomrule
\end{tabular}
\end{table}

\paragraph{At a declared target, minimizing resources and maximizing Intelligence per Dollar are the same act.} Fix $\kappa$ and a basis $b$, and restrict attention to the feasible plans that realize the target exactly ($A(\pi)=\kappa$). On that set the numerator, the number of tasks solved $|\mathcal{S}(\pi)|=\kappa N$ out of $N=|\mathcal{T}|$, is constant, so $\mathrm{IPD}(\pi,b)=\kappa N/R_\$(\pi,b)$ and $\mathrm{IPJ}(\pi,b)=\kappa N/R_J(\pi,b)$ are each that constant divided by a resource and strictly decreasing in it, and the argmax of either ratio is the argmin of the corresponding resource. Every point of the frontier is therefore an Intelligence per Dollar maximum, or an Intelligence per Joule maximum, among the plans that realize its own capability. What the constrained form adds is a comparison that stays well posed across plans of unequal capability, which Proposition~\ref{prop:degeneracy} shows the ratio is not.

\subsection{Measurement protocol}
\label{app:measure}
\paragraph{Benchmarks.} We evaluate on \NBENCH\ agentic benchmarks: one primary, on which every composed plan is costed, and three reported beside it. \textbf{Terminal-Bench V2.1} \citep{terminalbench2026} is the primary workload, \NTASKS\ curated tasks in which an agent receives a terminal environment and completes software engineering, system administration, data processing, and security work through multiple model turns and tool calls; unless stated otherwise, results use every task under Harbor's Terminus~2 harness with the protocol of the public leaderboard \citep{artificialanalysis}: 250 episodes (model turns), a per-task agent budget of the longer of 7{,}200\,s and the task's own, and automatic retries of API failures; in our runs, retries apply to API failures that occur before the agent acts, and are charged. Each model tier runs at the reasoning effort that is cheapest within 2.6 points of its best leaderboard entry, and reproduces its leaderboard score within \TBMaxRepGap\ points at the leaderboard's serving precision, except Qwen3.8-Flash-Next, which scores \TBFlashRepGap\ points below its leaderboard \TBFlashAAAcc\%; the configurations we serve ourselves, at 4-bit or FP8 and under the time budget on their own machine, score lower: Qwen3.8-27B \MachAccMin\% to \MachAccMax\% across the machines of Table~\ref{tab:mac}, and Qwen3.8-Flash-Next \MachHTwoFlashAcc\% on two H200s. The secondary workloads are \textbf{Terminal-Bench 4.0} \citep{terminalbench4}, a separate \TBFOURBOARD-task set, never pooled with the \NTASKS\ above; \textbf{SWE-bench Verified} \citep{swebench,swebenchverified}, human-validated GitHub issues judged by held-out tests under the same harness; and \textbf{GAIA} \citep{gaia}, multi-step assistant work under OpenHands. Appendix~\ref{app:sampling} gives the convention under which cost and energy are declared per field rather than per tier.

\paragraph{Provenance for the cross-benchmark table.} Table~\ref{tab:benchmarks} reports one group of rows per benchmark, each a separate campaign under its own harness; each carries a joule record, at the wall, for every stage run on owned hardware. $n$ is the denominator every accuracy in a group is taken over: the full task sets for TerminalBench V2.1 and GAIA; for SWE-bench Verified, all \SWETASKS\ issues; for Terminal-Bench 4.0, all \TBFOURBOARD\ tasks, the \TBFOUREXCL\ that request a GPU inside the task container given one. \emph{Local} is Qwen3.8-27B alone. On TerminalBench~V2.1 it runs on the laptop of Table~\ref{tab:cascade}, and its accuracy includes that build's format change and the attempts it loses to the time budget (Appendix~\ref{app:limits}); on the other benchmarks its accuracy is at leaderboard precision, the owned cost of the local stage on SWE-bench Verified and GAIA comes from a 128\,GB MacBook Pro M5~Max, at 8-bit and at 4-bit, and the rented cost of the SWE-bench Verified local stage from a shared H200. The single model in each group is the most accurate one we run on that benchmark: on TerminalBench V2.1, GPT-6~Astra, tied with GPT-5.6-sol at \$\TBSolTUSD\ per task; on Terminal-Bench~4.0, GPT-6~Astra at the reasoning effort of its best leaderboard entry \citep{aatbfour}. Every composition escalates on the deployed signal of \S\ref{sec:signal}; on GAIA the local-first system escalates \GAIALFFire\% of tasks, a threshold not set by the local-by-default rule of \S\ref{sec:envelope}, which selects on TerminalBench~V2.1 only. Harnesses are Terminus~2 on both Terminal-Bench task sets and on SWE-bench Verified, and OpenHands on GAIA. Under mini-swe-agent \citep{minisweagent}, public SWE-bench Verified scores run higher than our Terminus~2 targets: vals.ai reports 97.0\% for Claude Opus~5, 96.2\% for GPT-5.6-sol, 95.4\% for GLM-5.3 and 86.0\% for Qwen3.8-27B, and no longer runs new models on the benchmark because it has saturated \citep{valsswebench}; this is one reason Terminal-Bench, not SWE-bench, is our primary workload. The Fable~5.1 anchor is a cost denominator that sets no capability target, its cost on TerminalBench V2.1 at maximum effort (Table~\ref{tab:cascade}) derived from the leaderboard's per-task token counts and list prices; it is \TBFAAFableOneAcc\% at \$\TBFAAFableOneUSD\ on Terminal-Bench~4.0 at xhigh, and both are its most accurate entries with a cost \citep{artificialanalysis,aatbfour}.

\paragraph{Energy instrumentation.} We profile energy with the measurement harness of \citet{ipw2025}, extended here from single-turn inference to multi-turn agentic execution. Every machine we own is also metered at the wall, and every joule figure in this paper is stated at the wall. Appendix~\ref{app:attribution} gives the attribution path and the per-campaign divisors.

\paragraph{Cost basis.} We report every local figure on two bases, because what a task costs depends on whether the deployment owns the accelerator. The \emph{marginal} basis prices measured joules at the U.S.\ industrial electricity rate of \$0.0871/kWh \citep{eia2026}, which is what a task costs on hardware already bought. The \emph{amortized} basis instead prices local wall-clock at \$4.29 per GPU-hour, the on-demand H200 rate we pin throughout, a single provider's listed rate against a median of \$4.40 across the 35 providers that list one \citep{gpupricing}, which is what the same task costs a deployment that must rent; on this basis a desk machine, which has no rental market, is charged its list price amortized over \AmortYears\ years at \DutyPct\% duty. Cloud dollars are provider list price \citep{openaipricing,anthropicpricing,togetherpricing,fireworkspricing}, which is retail and already includes the provider's capital, cooling, and margin. Appendix~\ref{app:cost} gives both bases per tier, the worked conversion, and the sensitivity of the amortized figure to occupancy.

\subsection{Sampling protocol}
\label{app:sampling}

Every tier on the primary workload is evaluated over \KDEPTH\ independent runs of the full task set, and a reported accuracy is pooled across those runs and given with its denominator and, in Table~\ref{tab:cascade}, its 95\% interval (Appendix~\ref{app:limits}). Denominators are not assumed to be \NTASKS: where a figure is taken over a different count, that count is stated beside it. Cost and energy are declared per field rather than per tier, because a run that was graded was not always separately invoiced or metered; every continuation leg on the frontier is priced per task from billed attempts over all \KDEPTH\ runs. Table~\ref{tab:provenance} states, per tier, whether accuracy and energy come from one campaign. Where a field has no record, the cell is marked undetermined with its reason and is never imputed from a tier mean.

\paragraph{Single-run agentic evaluation is optimistic, and the optimism is bias rather than noise.} Re-running \NRERUN\ tiers past a single run moved \NFELL\ of them down against their single-run figures; the mean signed change is \OPTIMISMPT\,points down, from \OPTWORST\,points down for \OPTWORSTTIER\ to \OPTBEST\,points up for \OPTBESTTIER, the one tier that rose. Of the \NBEYONDSD\ tiers whose single-run figure sits beyond three run-to-run standard deviations of the corrected mean, the \NBEYONDSDDOWN\ that fell did so by \OPTZLO\ to \OPTZHI\ run-to-run standard deviations and \OPTBESTTIER\ rose by \OPTBESTZ; neither is a draw from the run-to-run distribution. On the earlier frontier, built on a GLM-5.2 first stage under the single-run convention and outside the plan space of Appendix~\ref{app:limits}, runs are not where the instability lives. Resampling runs accounts for a median \ROLLSHARE\% of the minimizing plan's variance, over \ROLLSHARELO\% to \ROLLSHAREHI\%, and resampling tasks for the rest: splitting the runs returns the same minimizer with probability \PSAMEROLLLO\ to \PSAMEROLLHI, and splitting the tasks with probability \PSAMETASKLO\ to \PSAMETASKHI\ on the marginal basis. More runs therefore did not buy a tighter interval. They bought a corrected mean. The same instability sits inside a single composed plan of that frontier: re-running the escalated leg of \FLIPPLAN, \FLIPESC\ of its \FLIPTOT\ escalated tasks (\FLIPPCT\%) flip between solved and unsolved, and per-run accuracy ranges from \ROLLLO\% to \ROLLHI\%.

\subsection{Energy attribution}
\label{app:attribution}
Attribution proceeds in two stages. The first resolves \emph{what} consumed power. The energy monitor samples every device the workload touches, accelerators and host CPU alike, at 50\,ms. Agents emit start and end lifecycle events, and the matching power window is integrated trapezoidally to joules. Windows are typed as \emph{inference} or \emph{tool}, which is what separates model time from time the agent spends running commands.

The second stage resolves \emph{whose} energy it was. A serving node runs many tasks at once, so the windows of concurrent tasks overlap and their integrals cannot simply be summed: doing so would charge the same accelerator-seconds to several tasks and inflate the total well above what the machine actually drew. We therefore take the machine's energy over a measurement period as the conserved quantity and divide it among the queries served in that period in proportion to the occupancy each one held. The divisor is campaign-specific and is recorded per campaign rather than assumed: the concurrency varies, from 6.0 to \GLMINFLIGHT\ tasks in flight in the other metered runs and \EINFLIGHT\ in the run of Qwen3.8-27B on one H200 (Table~\ref{tab:bases}). Applying one campaign's divisor to another would misattribute per-task energy by more than 2$\times$. A task's reported joules are its share of its own campaign's measured total, and the per-task figures in Table~\ref{tab:provenance} sum to the measured node total by construction.

This accounting is what makes concurrency legible rather than punitive. Running $n$ tasks in parallel raises utilization and lowers the energy charged to each, which is the regime a deployment operates in; a serial measurement would report a per-task energy that no production system ever pays. Cloud inference explicitly reports no GPU energy rather than zero, which is what prevents a cloud leg from silently contributing $0$ to a composition's total.

\subsection{The two cost bases}
\label{app:cost}
A deployment that owns an accelerator pays only for the energy a task draws; one that rents the identical accelerator pays for the wall-clock it occupies, at \$\GPUHOURRATE\ per GPU-hour. Across the tiers we serve ourselves that ratio runs from \OWNMULTLO$\times$ to \OWNMULTHI$\times$ for the same model on the same hardware (Table~\ref{tab:bases}). Because both figures come from the same campaign, the ratio reduces to the GPU-hour rate over the price of the electricity one board draws in that hour, so it tracks how hard the board is driven. The gap is a property of the cost basis rather than of the model, and no comparison that ranks models can see it, because all of them hold the machine implicit.

On the marginal basis, local dollars are $E \cdot p/(3.6\times10^{6})$ for measured joules $E$ and the EIA industrial rate $p = \$0.0871$/kWh, since one kWh is $3.6\times10^{6}$\,J: Qwen3.8-27B's \MachHBatchKJ\,kJ per task on one H200 costs \$\TBQwenOwn. Cloud dollars are provider list price applied to measured tokens.

\begin{table}[t]
\centering
\caption{\textbf{Pricing local wall-clock at a market GPU-hour rate rather than at marginal electricity raises local costs by \OWNMULTLO\ to \OWNMULTHI$\times$, and cuts the headline plan's multiplier from \LFMULT\ to \MULTAMORT.} Amortized dollars are a campaign's accelerator count $\times$ wall-clock hours $\times$ \$4.29/GPU-hour \citep{gpupricing}, over the attempts it served; the wall already reflects how many tasks ran at once (\emph{In flight}, agent time summed over attempts over the wall), so no occupancy divisor is assumed. Marginal dollars are the same campaign's measured joules at \$0.0871/kWh, so the ratio is the GPU-hour rate over the electricity one board draws in an hour. Gemma-4-31B's campaign wall was not recorded. The shaded headline row runs its first stage on the laptop of \S\ref{sec:envelope}, charged its list price over three years on the amortized basis (\S\ref{sec:measure}), and adds its unchanged provider leg to each basis's self-served legs.}
\label{tab:bases}
\setlength{\tabcolsep}{1.5pt}
\begin{tabular}{@{}lrrrrrr@{}}
\toprule
\textbf{Tier} & \textbf{Accel.} & \textbf{Campaign s} & \textbf{In flight} & \textbf{Marginal \$} & \textbf{Amortized \$} & \textbf{Ratio}  \\
\midrule
Qwen3.6-27B & 1 & 11{,}439 & 7.4 & 0.0020 & 0.153 & 77$\times$ \\
Qwen3.8-27B & 1 & \QWENCAMPAIGNS & \EINFLIGHT & \TBQwenOwn & \TBQwenRent & \QWENRATIO$\times$ \\
Gemma-4-31B & 2 & n/a & n/a & 0.0034 & n/a & n/a \\
MiniMax-M3 & 4 & 13{,}316 & 7.6 & 0.0077 & 0.713 & 93$\times$ \\
GLM-5.2 & 8 & 11{,}754 & 6.0 & 0.0110 & 1.259 & 115$\times$ \\
GLM-5.3 & 8 & \GLMCAMPAIGNS & \GLMINFLIGHT & \TBGLMOwn & \TBGLMRent & \GLMRATIO$\times$ \\
\dotline
\rowcolor{hlrow} Headline plan (Table~\ref{tab:cascade}) & laptop + 8 & n/a & n/a & \LFUSD & \LFUSDRENT & \HEADRATIO$\times$ \\
\bottomrule
\end{tabular}
\end{table}

The amortized figure is sensitive to occupancy, because it charges whole accelerators for wall-clock while the marginal figure charges only the energy actually drawn. Served on one H200 at one task in flight, the headline plan's first stage alone would cost \$\EONEUSD\ per task on rented hardware and the plan \$\HEADONEUSD, still \HEADONEMULT\ below the Fable~5.1 anchor; at the \EINFLIGHT\ tasks the H200's campaign kept in flight, sixteen nominal, the plan would cost \$\TBHeadDCRent, and with its first stage on the laptop, one task at a time at the laptop's amortized list price, it costs \$\LFUSDRENT. Characterizing that curve is the largest open measurement in this work.

\subsection{Per-tier measurement provenance}
\label{app:prov}
Table~\ref{tab:provenance} records, for each tier served on-prem, the hardware allocation and whether energy and accuracy come from the same campaign.

\begin{table}[t]
\centering
\caption{\textbf{On owned hardware Intelligence per Dollar is Intelligence per Joule at one electricity rate, so the two rank the measured tiers identically; the tier that leads both, Qwen3.6-27B, is the least accurate of those whose energy and accuracy we measure ourselves.} The ratio form of Appendix~\ref{app:formal} on TerminalBench V2.1 for the \NMETERED\ tiers with a measured energy cell; on the rented basis, which prices wall-clock rather than joules, the two rankings need not match (Appendix~\ref{app:cost}). Energy per task spans \JSPANMEASURED$\times$, from \PROVKJMIN\ to \PROVKJMAX\,kJ, set largely by hardware allocation; IPJ and IPD each span 4.3$\times$ in the opposite direction. Qwen3.6-27B leads both at \TBLOCALPCT\% accuracy while GLM-5.3, at \TBGLMAcc\%, is last on both. \emph{Same campaign} marks whether accuracy and energy come from one campaign; \emph{imported} marks a cell from an external ladder run. We hold power traces per campaign, so the \JSPANMEASURED$\times$ span is a ratio of point estimates. The shaded row is the headline's first-stage model, which the headline serves on the laptop of Table~\ref{tab:mac}.}
\label{tab:provenance}
\begin{tabular}{llrrrl}
\toprule
\textbf{Tier} & \textbf{Hardware} & \textbf{kJ/task} & \textbf{IPJ} & \textbf{IPD} & \textbf{Same campaign}  \\
 & & & \textbf{(tasks/MJ)} & \textbf{(tasks/\$)} &  \\
\midrule
Qwen3.6-27B & 1$\times$H200 & \textbf{82.7} & \textbf{6.66} & \textbf{\IPDWINOWN} & yes \\
\rowcolor{hlrow} Qwen3.8-27B & 1$\times$H200 & \underline{\MachHBatchKJ} & \underline{\QWENIPJ} & \underline{\QWENIPD} & yes \\
Gemma-4-31B & 2 accelerators & 141.4 & 1.99 & 82.1 & imported \\
MiniMax-M3 & 4$\times$H200 & 318.4 & 1.87 & 77.3 & yes \\
GLM-5.2 & 8$\times$H200 & 453.7 & 1.72 & 71.0 & no \\
GLM-5.3 & 8$\times$H200 & \TBGLMKJ & \TBGLMIPJ & \TBGLMIPD & yes \\
\bottomrule
\end{tabular}
\end{table}

\section{Extended Experimental Results}
\label{app:findings}
This appendix reports the full results behind \S\ref{sec:findings}. \S\ref{app:taskflow}, \S\ref{app:headline}, \S\ref{app:envelope}, and \S\ref{app:beyond} expand \S\ref{sec:envelope}, \S\ref{app:desk} expands \S\ref{sec:middleware} and \S\ref{app:appleboard} isolates the machine axis, \S\ref{app:middleware} expands \S\ref{sec:signal}, Appendix~\ref{app:limits} expands the capability-target sweep of \S\ref{sec:envelope}, \S\ref{app:objectives} ranks the tiers that carry a latency distribution on each objective of \S\ref{sec:obj}, and \S\ref{app:fleet} reports the one time series in this paper.

\subsection{Where the headline system's tasks go}
\label{app:taskflow}
\begin{figure}[t]
    \centering
    \includegraphics[width=0.95\textwidth]{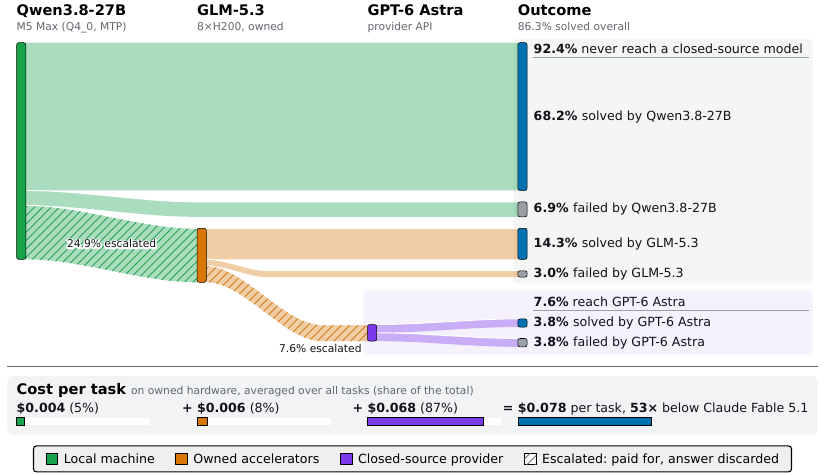}
    \caption{\textbf{Intelligence System composition on TerminalBench~V2.1: \LFLOCALSHARE\ of tasks stay local.} Band widths are shares of all tasks; hatched bands are escalated work, paid for and discarded.}
    \label{fig:taskflow}
\end{figure}

Figure~\ref{fig:taskflow} follows every task of TerminalBench~V2.1 through the headline Intelligence System of \S\ref{sec:envelope}.

\subsection{The headline system in more detail}
\label{app:headline}
\paragraph{What the selection rule costs.} The rule of \S\ref{sec:envelope} selects Qwen3.8-27B at \HeadFormat\ with multi-token prediction for the laptop; at \AltFormat\ the rule reaches \RuleAltAcc\%. Alone on the laptop, the \HeadFormat\ build solves \MachMFiveMaxQZeroAcc\% and loses \MachMFiveMaxQZeroAccTimeout\ points to the time budget, against \MachMFiveMaxAcc\% and \MachMFiveMaxAccTimeout\ points at \AltFormat. Without the rule's last two requirements, on the shares kept on the laptop and sent to a closed-source provider, the \HeadFormat\ build reaches \RuleFreeAcc\% at a looser threshold but keeps only \RuleFreeLocal\% of tasks on the laptop, so the two requirements cost \RuleGiveUp\ points. The recall of \RuleRecall\ is over the failed attempts other than the solves the laptop loses to the time budget, which always escalate; counting those, the signal escalates \ESCCAUGHT\ of the \LOCALFAILS\ failed attempts of \S\ref{sec:signal}.

\paragraph{Rented cost and escalation.} The costs of \S\ref{sec:envelope} are on owned hardware; on rented hardware the same plan costs \$\LFUSDRENT\ per task, \LFMULTRENT\ below the anchor and \LFASTRARENTCMP. Retrying the local stage once before escalating keeps \RETRYLOCAL\ of tasks on the laptop and reaches \RETRYACC\ at \RETRYMULT\ below the anchor on owned hardware.

\paragraph{How each escalated leg is priced.} GPT-6 Astra is priced per task from its own tokens at list price, as every cloud tier is. Every continuation leg in Table~\ref{tab:cascade} is priced per task from billed attempts over all \KDEPTH\ runs (Appendix~\ref{app:sampling}). This matters because escalated tasks are the ones the local tier failed: on the Qwen3.8-27B escalation set they cost \ASTRAESCPREM$\times$ (GPT-6~Astra) to \SOLESCPREM$\times$ (GPT-5.6-sol) the workload-average cost per task, and GLM-5.3 runs \GLMESCPREM$\times$ its mean agent time, so pricing them at the workload mean would understate every escalated row. A leg that receives only tasks both earlier stages escalated is costlier again: weighting each task's measured cost by how likely both stages are to escalate it puts the headline's GPT-6~Astra leg at \ASTRADEPTH$\times$ the singly escalated set, so the tasks the headline sends to it cost \ASTRAESCPREMHEAD$\times$ its mean of \$\ASTRAMEANUSD.

\paragraph{Per-task agreement with GPT-6~Astra.} Across the \KDEPTH\ runs, on \COVERONLYPLAN\ of task attempts the local-first system solves what GPT-6~Astra served alone misses and on \COVERONLYASTRA\ the reverse; choosing between the two per task would require reading the verifier, so no deployable plan realizes their union.

\paragraph{The same composition on the other benchmarks.} GAIA's local failures are answers that complete and are wrong rather than attempts that error or time out: a signal reading errors and the time budget fires on only \GAIAESCFIRE\ of tasks. With the trace judge of \S\ref{sec:signal}, a local-first Intelligence System reaches \GAIALFACC, against \GAIALOCALSOLO\ for the same local stage run alone (Table~\ref{tab:benchmarks}), but not the \GAIAFRONT\% of the best single tier. Starting from GLM-5.3 on owned accelerators instead reaches \GAIAGLMFirstAcc\%, \GAIAGLMFirstVsAstra\ points above GPT-6~Astra served alone at \GAIAGLMFirstVsAstraOwnCost\ lower owned cost. On Terminal-Bench~4.0 a local first stage adds nothing: Qwen3.8-27B $\rightarrow$ GLM-5.3 $\rightarrow$ GPT-6~Astra matches GLM-5.3 $\rightarrow$ GPT-6~Astra at the same cost while drawing \TBFLocalSaves\,kJ more per task. SWE-bench Verified repeats the TerminalBench~V2.1 result: Qwen3.8-27B $\rightarrow$ GLM-5.3 $\rightarrow$ GPT-6~Astra reaches \SWEHeadAcc\% over its \SWETASKS\ tasks, \SWEHeadVsSol\ points above GPT-5.6-sol served alone at \SWEHeadVsSolCost\ lower rented cost (Table~\ref{tab:benchmarks} instead compares against Claude~Opus~5, the most accurate single model, on owned cost), with \SWEHeadNoClosed\% of tasks never reaching a provider; starting from GLM-5.3 instead is \SWELFVsGLMFirst\ points more accurate at \SWELFVsGLMFirstCost\ the owned cost.

\subsection{Output tokens do not predict task success}
\label{app:envelope}

For each tier we take its per-task record on TerminalBench V2.1 and compute the point-biserial correlation between the output tokens a task consumed and whether that task was solved (Table~\ref{tab:tokencorr}). The statistic is computed \emph{within} each tier, never pooled across tiers, because pooling would confound which model ran with how many tokens it emitted: a weaker model that is also more verbose would manufacture a negative correlation with no within-model meaning. Tiers are pooled only at the last step, through a Fisher $z$ transform rather than an arithmetic mean of correlations.

\begin{table}[t]
\centering
\caption{\textbf{Spending more output tokens on a task predicts failing it, in each of the fifteen tiers we compute it for.} Point-biserial correlation between per-task output tokens and task success within each tier on TerminalBench V2.1, over single-run records from campaigns that predate the leaderboard protocol (\S\ref{sec:measure}), not the pooled multi-run accuracies used elsewhere. All fifteen coefficients are negative (Fisher $z$ pooled mean $-0.281$, range $-0.482$ to $-0.100$). Weak models being verbose does not explain it: the two most negative tiers sit mid-pack on accuracy, and the least negative, Gemini~3.7~Flash, among the most accurate. Providers meter output tokens, so a buyer is billed for the quantity that anti-predicts the outcome they want.}
\label{tab:tokencorr}
\begin{tabular}{lrrrr}
\toprule
\textbf{Model} & \textbf{Accuracy} & \textbf{$n$} & \textbf{Mean output tokens} & \textbf{$r_{pb}$}  \\
\midrule
\TOKENCORRROWS
\bottomrule
\end{tabular}
\end{table}

\subsection{What the measurements show beyond accuracy}
\label{app:beyond}
\paragraph{On TerminalBench V2.1 under the tasks' own timeouts, cloud tiers fail by being wrong; local and on-prem tiers fail by running out of time.} Grading 1{,}900 attempts by terminal state separates two failure modes that a single accuracy column hides. Frontier cloud tiers fail by being \emph{wrong}: GPT-5.6-sol returns an incorrect answer on 20.5\% of attempts and times out on 5.1\%. Local and on-prem tiers fail by running \emph{out of time}: MiniMax-M3 times out on 23.4\% and is wrong on 16.9\%, and Gemma-4-31B times out on 23.6\%, the opposite bottleneck on the same benchmark. The timeouts are exhaustion rather than stalls, since median episode counts run 6 to 7 on solved tasks against 26 to 45 for cloud timeouts and 80 for MiniMax-M3, and granting four times the agent timeout to the tasks Gemma-4-31B never solved converts 7 of 21 into wrong answers and none into solutions. On the harder Terminal-Bench 4.0 set the local tier is bound by capability rather than time: Qwen3.8-27B solves \TBFOURLOCAL\% of the \TBFOURTASKS\ tasks under the benchmark's own timeouts, and its failures divide almost evenly, \TBFOURWRONG\ completed-but-wrong against \TBFOURTIMEOUT\ timed out per run on average. An escalation signal that reads wall-clock catches the TerminalBench~V2.1 local failure mode almost for free, although under the two-hour budget of Appendix~\ref{app:measure} most of Qwen3.8-27B's failures complete, which is why the escalation signal of \S\ref{sec:middleware-def} adds a trace judge (\S\ref{sec:signal}).

\begin{table}[t]
\centering
\caption{\textbf{A single serving flag moves a local or on-prem tier's accuracy by \ServSpanLo\ to \ServSpanHi\ points, and the failure is indistinguishable from a capability limit.} Each row is the same model, benchmark, harness, and hardware under two serving configurations that differ in one flag; the cells come from these serving-flag runs, not from each tier's accuracy of record (Figure~\ref{fig:ipd-ipj}). GLM-5.2 emits DeepSeek-R1-format reasoning the harness cannot parse without the matching flag, so about 44\% of its turns become error text. Qwen3.6-27B emits tool calls as plain text that Codex CLI cannot see as structured calls, so the agent exits after about one call per task; Terminus~2 parses text itself and is unaffected. DeepSeek-V4-Flash overflowed a context window we had capped at a fraction of what the model supports, and the overflows were logged as timeouts; its corrected cell is the mean of the three complete runs at the raised context length over all \NTASKS\ tasks, a fourth, interrupted run excluded. That flag moves the tier by \ServSpanDS\ points, far less than the other two, so the size of the effect is a property of the flag rather than of misconfiguration in general.}
\label{tab:serving}
\setlength{\tabcolsep}{4pt}
\begin{tabular}{@{}ll>{\raggedright\arraybackslash}p{0.28\textwidth}rr@{}}
\toprule
\textbf{Tier} & \textbf{Harness} & \textbf{Serving flag} & \textbf{Misconfigured} & \textbf{Corrected}  \\
\midrule
GLM-5.2 & Terminus~2 & \texttt{-{}-reasoning-parser deepseek\_r1} & \ServMisGLM\% & \ServCorrGLM\% \\
Qwen3.6-27B & Codex CLI & vLLM tool-call parser & \ServMisQwen\% & \ServCorrQwen\% \\
DeepSeek-V4-Flash & Terminus~2 & \texttt{-{}-max-model-len} 64K $\rightarrow$ 128K & \ServMisDS\% & \ServCorrDS\% \\
\bottomrule
\end{tabular}
\end{table}

\paragraph{A serving flag can cost more accuracy than the choice of engine.} The engine comparison of \S\ref{app:layers} shows that \emph{which} engine serves a model barely matters. How it is configured for that model matters enormously, and the three cases in Table~\ref{tab:serving} move a tier by \ServSpanLo\ to \ServSpanHi\ accuracy points on a single flag. What makes them worth reporting is not that misconfiguration is possible but that it is \emph{invisible}: in each case the tier produced a plausible low score with a plausible failure mode. We found each one only by instrumenting below the accuracy number, at the level of generated tokens and parsed turns.

\subsection{Desk machines against a datacenter accelerator}
\label{app:desk}
A desk-class Intelligence System built on \DESKPLAN\ solves \DESKACC\ of TerminalBench V2.1 over five runs of every task, \DESKGPUGAP\ points below the same weights on an H200 serving sixteen tasks, because \DESKCUT\ of its attempts run past the per-task time budget at its decode speed; faster machines lose less, \MachMFiveMaxQZeroCut\% on the headline's M5~Max build and \MachHBatchCut\% on the batched H200 of Table~\ref{tab:mac}.

Scored on the same tasks, \DESKGPUSENT\ The 48\,GB laptop draws fewer joules per solved task than the batched H200 in only \MCMacAhead\ of parameter draws (Appendix~\ref{app:limits}).

A denominator that counts attempts rather than completed tasks rewards a system for abandoning work. A slower accelerator draws less power over a shorter attempt when the attempt ends in a timeout rather than an answer: serving Qwen3.6-27B on the slower \mdl{L40S} draws \KJTASKSLOW\,kJ per task against \KJTASKFAST\,kJ on the faster \mdl{H200}, so by the per-task measure the \mdl{L40S} is the more efficient choice. Per \emph{solved} task the ordering inverts, \KJCLEAREDSLOW\,kJ against \KJCLEAREDFAST\,kJ, a factor of \KJINVERT, so the per-task ranking is the degeneracy the objective of \S\ref{sec:obj} exists to exclude.

\subsection{Generational energy on consumer silicon}
\label{app:appleboard}
\begin{figure}[t]
    \centering
    \includegraphics[width=0.8\textwidth]{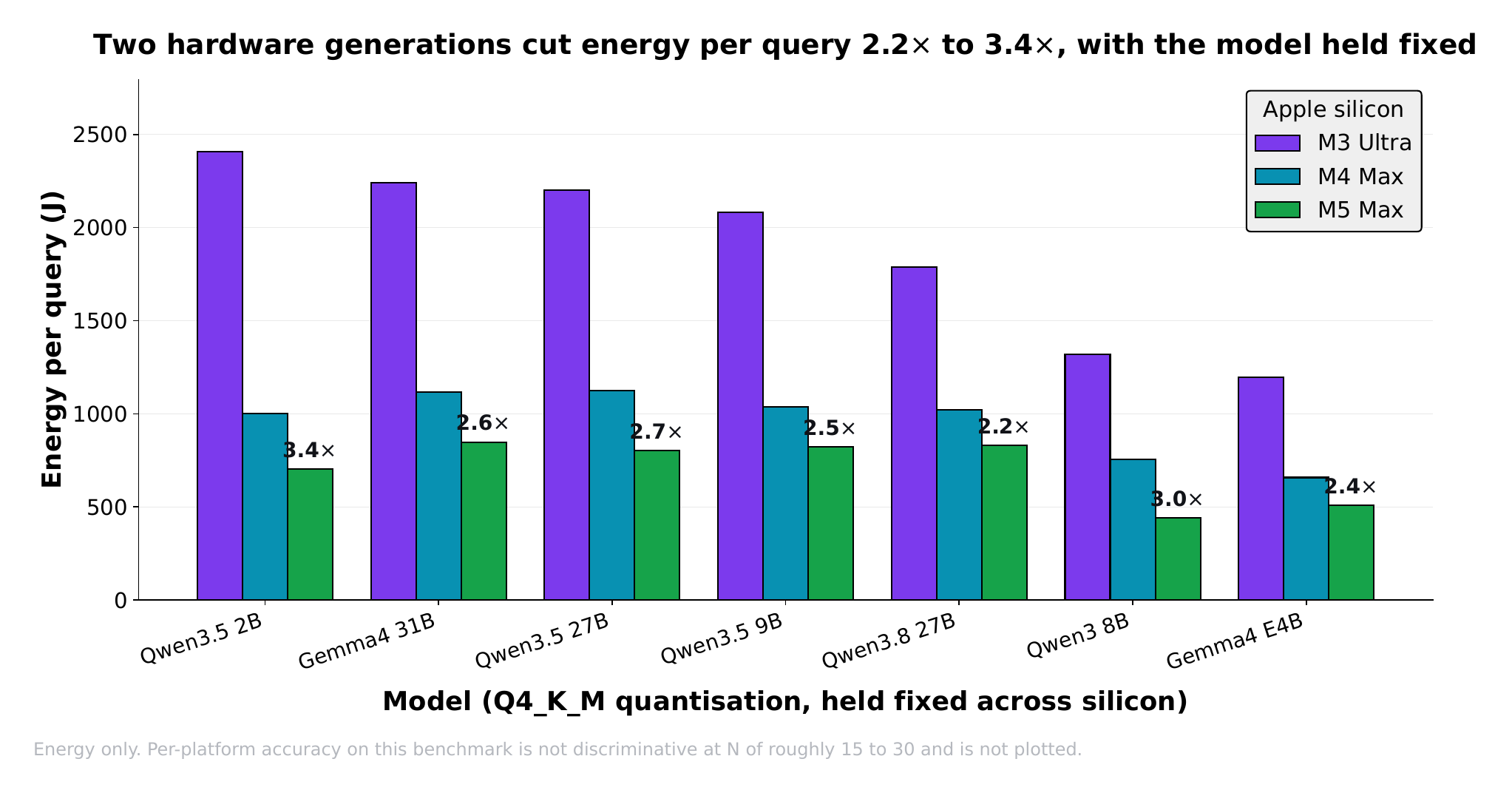}
    \caption{\textbf{Holding the model fixed, two generations of consumer silicon cut energy per query 2.2$\times$ to 3.4$\times$.} Seven open-weight models at Q4\_K\_M on the \textsc{ipw} benchmark, on Mac Studio M3~Ultra, Mac Studio M4~Max, and MacBook Pro M5~Max \citep{applem4,macstudio2025,applem5}; the ordering is monotone for every model, with a mean ratio of 2.7$\times$. Energy only: per-platform accuracy varies by up to 15.9 points for an identical model and quantization at $N$ of 15 to 30, inside binomial noise. Joules per query are not comparable to joules per task on TerminalBench V2.1 (\S\ref{sec:measure}).}
    \label{fig:apple}
\end{figure}

Figure~\ref{fig:apple} holds the model and the quantization fixed and varies only the silicon generation, which is the cleanest isolation of the machines axis we have: the same weights, the same precision, three generations of one vendor's consumer parts.

\subsection{The escalation grid}
\label{app:middleware}

\paragraph{What the signal ranking does and does not establish.} The AUCs in Table~\ref{tab:signals} are scored per run over all \KDEPTH\ runs of the Qwen3.8-27B first stage and pooled. The rows rank candidate signals by what each reads. They do not describe how the rest of the paper is charged: every cost and accuracy figure in \S\ref{sec:envelope} is charged under the deployable signal of \S\ref{sec:middleware-def}, which combines the error and time-budget flags with the trace judge in the first row. $^\ddagger$ On SWE-bench the runtime signal is read as a turn and effort count.

\begin{figure}[t]
    \centering
    \includegraphics[width=0.8\textwidth]{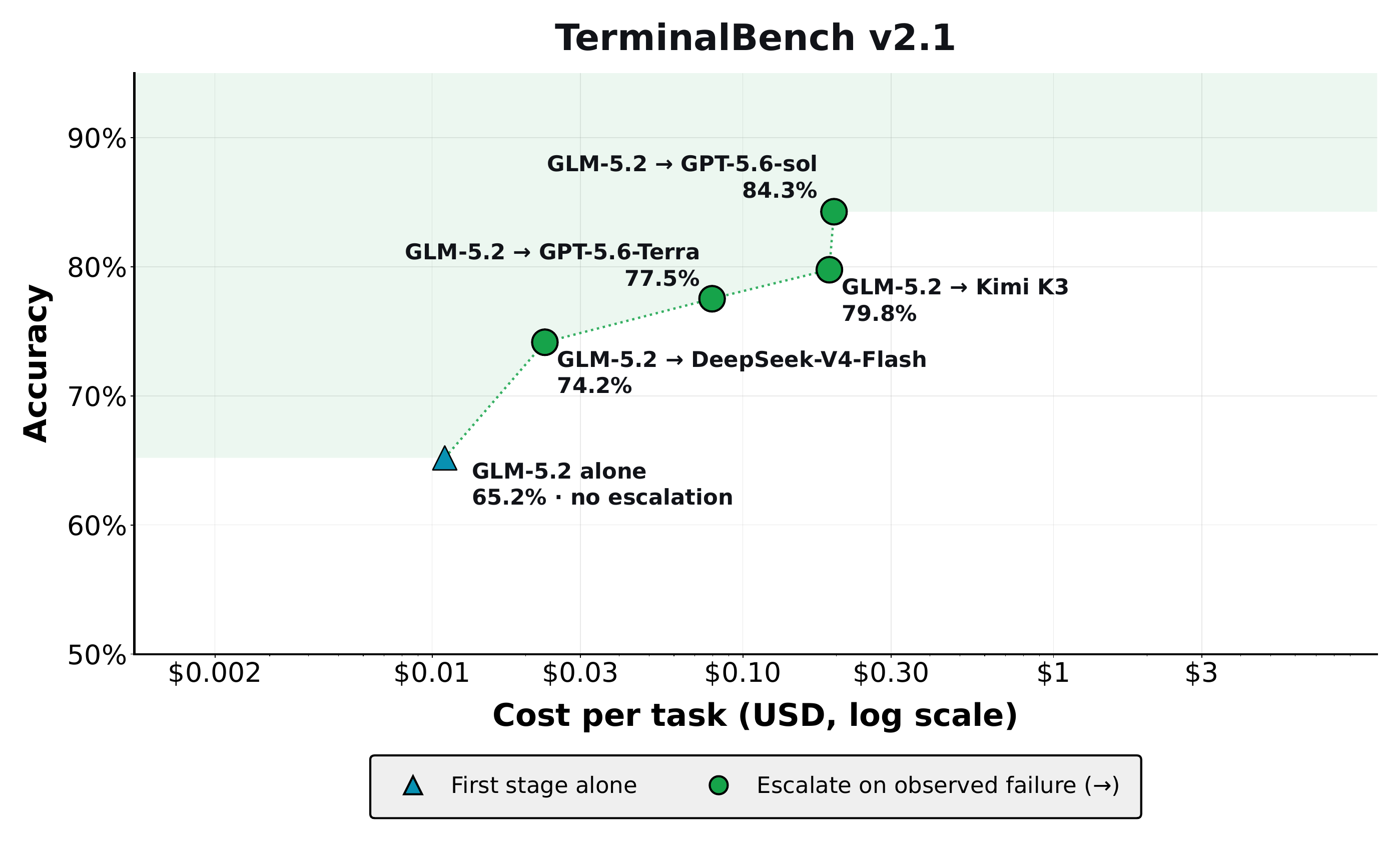}
    \caption{\textbf{In the earlier single-run grid, four of the ten escalate-on-failure plans over the GLM-5.2 first stage lie on the Pareto frontier.} The four GLM-5.2 cells of the grid behind Table~\ref{tab:grid} that no other cell matches or beats on both accuracy and cost, with GLM-5.2 alone, on the marginal basis (Appendix~\ref{app:cost}); the cheapest, GLM-5.2 $\rightarrow$ DeepSeek-V4-Flash at 74.2\% and \$0.0231 per task, ranks below the table's top ten. The other six GLM-5.2 cells are not plotted: GLM-5.2 $\rightarrow$ GPT-5.6-sol is cheaper than each of them and more accurate than all but GLM-5.2 $\rightarrow$ Gemini~3.7~Flash, which it ties at 84.3\%.}
    \label{fig:cascade}
\end{figure}

Table~\ref{tab:grid} reports the earlier single-run grid of first-stage and escalation-target pairings, scored under the previous accuracy convention and outside the plan space of Appendix~\ref{app:limits}. The grid paired the four open-weight tiers we then served, GLM-5.2, MiniMax-M3, Qwen3.6-27B and Gemma-4-31B, with the ten cloud tiers that then carried a per-task cost, under the escalate-on-observed-failure policy, scored on the same 89 tasks: 40 costed cells. Table~\ref{tab:cascade} instead reports plans from the plan space of Appendix~\ref{app:limits}, so its first stages need not appear among the four swept here. Accuracy across the 40 cells ranges from 46.1\% to 84.3\%. Figure~\ref{fig:cascade} plots the four GLM-5.2 cells that lie on the grid's Pareto frontier, escalating to DeepSeek-V4-Flash, GPT-5.6-Terra, Kimi~K3 and GPT-5.6-sol.

\begin{table}[t]
\centering
\caption{\textbf{The first stage sets the band and the escalation target sets where in it the cell lands: no Gemma-4-31B pairing reaches what the worst GLM-5.2 pairing does.} Top ten cells of the 40-cell escalate-on-observed-failure grid, ranked by accuracy and then by cost, and each first stage's range across its ten targets. Each cell escalates every task on which its first stage errored or exhausted its time budget. \emph{vs Fable~5} divides Claude Fable~5's \$3.36 per task, the anchor when the grid was scored, by each cell's cost; \emph{Recovered} is escalated tasks the cloud tier solved over those escalated. The bands overlap only at their edges except between Qwen3.6-27B and MiniMax-M3, the sense in which the first stage must be competent (\S\ref{sec:objectives}).}
\label{tab:grid}
\setlength{\tabcolsep}{5.5pt}
\begin{tabular}{llrrrr}
\toprule
\textbf{First stage} & \textbf{Escalation target} & \textbf{Accuracy} & \textbf{\$/task} & \textbf{vs Fable~5} & \textbf{Recovered}  \\
\midrule
GLM-5.2 & GPT-5.6-sol & \textbf{84.3\%} & 0.1965 & 17$\times$ & 25/35 \\
GLM-5.2 & Gemini~3.7~Flash & \textbf{84.3\%} & 0.2292 & 15$\times$ & 25/35 \\
GLM-5.2 & GPT-5.5 & \underline{80.9\%} & 0.3099 & 11$\times$ & 22/35 \\
GLM-5.2 & Opus~5 & \underline{80.9\%} & 0.3649 & 9$\times$ & 22/35 \\
GLM-5.2 & Fugu~Ultra & \underline{80.9\%} & 0.7776 & 4$\times$ & 22/35 \\
GLM-5.2 & Kimi~K3 & 79.8\% & \underline{0.1898} & \underline{18$\times$} & 21/35 \\
GLM-5.2 & Opus~4.8 & 79.8\% & 0.5195 & 6$\times$ & 21/35 \\
GLM-5.2 & GPT-5.6-Terra & 77.5\% & \textbf{0.0796} & \textbf{42$\times$} & 19/35 \\
MiniMax-M3 & Gemini~3.7~Flash & 75.3\% & 0.2442 & 14$\times$ & 25/37 \\
MiniMax-M3 & GPT-5.5 & 75.3\% & 0.3228 & 10$\times$ & 25/37 \\
\dotline
\multicolumn{6}{l}{\emph{Per first stage, across its ten escalation targets:}} \\
GLM-5.2 & (10 targets) & 74.2 to 84.3\% & & & \\
MiniMax-M3 & (10 targets) & 66.3 to 75.3\% & & & \\
Qwen3.6-27B & (10 targets) & 61.8 to 74.2\% & & & \\
Gemma-4-31B & (10 targets) & 46.1 to 50.6\% & & & \\
\bottomrule
\end{tabular}
\end{table}

Its best cell, GLM-5.2 escalating to GPT-5.6-sol, is the grid's maximum, tied on accuracy by GLM-5.2 escalating to Gemini~3.7~Flash at a higher cost, and is reported as such, not as a plan fixed in advance. Because the cell was selected on the same 89 tasks on which its accuracy is then reported, and because 40 cells under five policies is 200 estimates each carrying a binomial standard error of roughly 4\,pp at $n{=}89$, the reported 84.3\% is an optimistic estimate of what either pairing would achieve on fresh tasks. We hold out no split for this grid, so we cannot correct the bias, only disclose it.

\subsection{Objectives}
\label{app:objectives}

Table~\ref{tab:objectives} ranks the six tiers carrying a measured Kaplan--Meier latency distribution by accuracy, dollars per task on the marginal basis, and median latency.

\begin{table}[t]
\centering
\caption{\textbf{Among the six tiers with a latency distribution, the most accurate costs \COSTRANKRATIO$\times$ as much as the cheapest, Qwen3.6-27B, on the marginal basis and \COSTRANKRATIORENT$\times$ Qwen3.6-27B's cost on the amortized basis (Table~\ref{tab:bases}), and takes 1.2$\times$ the fastest system's time.} Accuracies are from the earlier campaigns that carry a latency distribution, not the leaderboard-protocol runs of \S\ref{sec:measure} (GPT-5.6-sol \TBSolTAcc\% there), pooled over each tier's own runs with crashed attempts dropped as in every other table; Opus~5 is over the runs it completed. Latency is a Kaplan--Meier median over right-censored per-task wall-clock, so tasks cut off at the harness timeout count as bounds rather than being dropped. Joules are absent because closed-weight tiers report no per-task energy (\S\ref{sec:machines}).}
\label{tab:objectives}
\begin{tabular}{lrrr}
\toprule
\textbf{System} & \textbf{Accuracy} & \textbf{\$/task} & \textbf{Latency (KM median, s)}  \\
\midrule
GPT-5.6-sol & \textbf{73.9\%} & 0.3240 & \underline{134} \\
Claude Opus~5 & \underline{71.0\%} & 0.9000 & 445 \\
Sakana Fugu Ultra & 70.9\% & 1.5200 & 492 \\
DeepSeek-V4-Flash & 66.3\% & \underline{0.0210} & 459 \\
GPT-5.6-Terra & 63.5\% & 0.0990 & \textbf{108} \\
Qwen3.6-27B & 55.1\% & \textbf{0.0020} & 986 \\
\bottomrule
\end{tabular}
\end{table}

\subsection{Local efficiency over time}
\label{app:fleet}

\begin{figure}[t]
    \centering
    \includegraphics[width=0.8\textwidth]{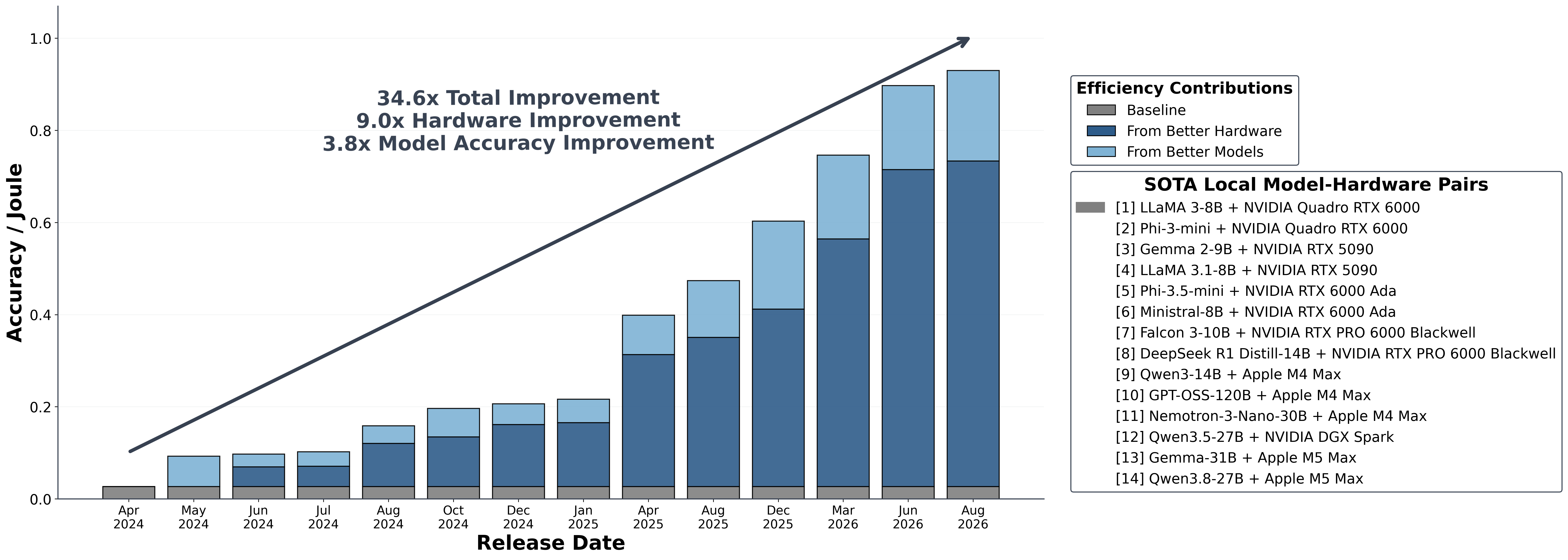}
    \caption{\textbf{Local intelligence per joule has improved 34.6$\times$ since 2024.} Accuracy per joule for the state-of-the-art local model and accelerator pairing at each release date, split into machine and model gains, whose compounding makes a laptop-class local tier competent enough to compose with a frontier one. The series and its split are from the published Intelligence per Watt results \citep{ipw2025}; accuracy there is a mean over MMLU-Pro, SuperGPQA, NaturalReasoning, and WildChat, not TerminalBench~V2.1. Every result we measure ourselves is cross-sectional.}
    \label{fig:longitudinal}
\end{figure}

Figure~\ref{fig:longitudinal} tracks accuracy per joule for the best local model and accelerator pairing at each release date, according to the published Intelligence per Watt results \citep{ipw2025}. This trend is the precondition for the question this paper asks, and it is prior work's rather than ours, including its split into machine and model gains.

\section{What a Selection Layer Over the Plane Would Expose}
\label{app:plane}
Nothing in this paper builds a layer that selects over the Intelligence Control Plane, but the measurements constrain what one would have to expose. Its interface would be a task, an objective, and constraints in, and an execution plan out. A plan is a directed composition over configurations rather than a single assignment; the policies evaluated in \S\ref{sec:signal} correspond to a sequential composition with an escalation predicate, and cloud-plan/local-execute to a composition with a data dependency between stages. Every execution emits a trace recording model, middleware, machine, tokens, tool calls, latency, dollars, joules, and outcome, which is the same record the measurements in this paper are built from.

\section{Extended Discussion and Limitations}
\label{app:discussion}

\S\ref{sec:findings} reports what the measurements show. This section states what they imply and what they do not support.

Selection operates over Intelligence Systems rather than over models, against requirements the deployment declares. No application can settle the deployment question by choosing a model, and not because the choice is difficult: the answer is a function of what the request requires, and a ranking of models cannot encode requirements (\S\ref{sec:obj}). Two deployments with the same accuracy requirement and different ownership requirements are served by different Intelligence Systems on the same benchmark on the same day (\S\ref{sec:middleware}). That is the argument for holding the decision in a layer that accepts a service-level agreement rather than compiling a model name into an application. This paper specifies what such a layer would search and measures the space it would search in; it does not build one, and Appendix~\ref{app:plane} states what one would have to expose.

Owned hardware requires capital that the marginal basis does not price. The marginal basis prices measured joules at the U.S.\ industrial electricity rate, which is what a task costs on hardware already purchased; it does not price purchasing it (\S\ref{sec:measure}). A deployment without a workstation or a cluster faces the amortized basis instead, under which the same task costs \OWNMULTLO\ to \OWNMULTHI$\times$ more (Appendix~\ref{app:cost}). That capital amortizes over every task the machine subsequently serves, so the ownership advantage increases with sustained traffic and is weakest for deployments whose volume is low or intermittent.

Closed-provider energy is unmeasurable, and the direction of the resulting gap is unknown. No party outside a closed provider can measure the energy of a task that provider serves, so every energy comparison in this paper excludes closed-weight tiers (\S\ref{sec:machines}, Table~\ref{tab:machines}). The obstruction is not only that the accelerator, quantization, inference engine, kernels, and even the model behind an endpoint are undisclosed: a provider may also route queries to smaller or cheaper models, exit early, or otherwise vary the computation per request, and the behavior of a single named endpoint has been shown to change substantially over months \citep{chatgptdrift}. A provider operating at scale on custom silicon at high occupancy may therefore be more energy-efficient per completed task than a local workstation, and nothing we measure excludes that. The case for owning hardware consequently does not rest on energy: it rests on the asset, on data that never leaves the premises, and on the absence of any payment beyond marginal energy and amortized capital, none of which the energy comparison decides.

Any specific Intelligence System is provisional: new models, middleware, and machines arrive on a timescale shorter than a deployment's lifetime (Appendix~\ref{app:fleet}), although our own artifacts are cross-sectional and do not measure that turnover. What we observe across the configurations we measure is a structure rather than a configuration: the cheapest system starts from a local stage at \NLMTNEW\ of the \NLMTALL\ targets from \KAPPALOW\ to \KAPPAHIGH\ on owned hardware and at \NLMTRENTOF\ of them on rented hardware, and a stronger local model extends how far that holds (\S\ref{sec:objectives}). A deployment should therefore select a strategy and re-select its configuration as the models, middleware, and machines available change, which is the function Appendix~\ref{app:plane} describes.

\section{Provenance Behind the Stated Limitations}
\label{app:limits}
Appendix~\ref{app:discussion} states the limitations that bear most directly on the claims. This section records the rest, and where each is visible in the artifacts.

\paragraph{First, four of the agreement's terms are instrumented and three are not.} Accuracy, dollars and joules are instrumented for every tier of Table~\ref{tab:provenance} and latency for the six tiers of Table~\ref{tab:objectives}; a field without a record carries an explicit undetermined marker with its reason. Ownership appears as the basis $b$ of Eq.~\ref{eq:objective} and is recorded per row in Appendix~\ref{app:cost}, which is a declared input rather than a measurement. No artifact in this work records a security posture or a privacy property, such as whether data may leave the premises (\S\ref{sec:obj}), for any system; those requirements are never scored, so no row should be read as evidence about them.

\paragraph{Second, where local and on-prem first stages are displaced.} The frontier is the resource-minimal Intelligence System at every capability target, scored as in \S\ref{sec:envelope}. It is a step function of the capability target; we call each step, over which one plan stays cheapest, a \emph{facet}. The plan space is every single tier and every escalation plan up to three stages deep over the tiers we cost, and the headline plan with its local stage retried once before escalating (Appendix~\ref{app:headline}); local and on-prem tiers other than GLM-5.3 are admitted as first stages only. On the owned basis the frontier resolves to \NFACETSOWNNEW\ facets, \OWNFACETSHAVE\ an owned first stage: \FACETNARROWN, reaching \FACETTOPOWNACC\%; above it \FACETABOVEPHRASE, and the anchor's accuracy of \ANCHORACC\ is out of reach of every plan. On the rented basis the frontier resolves to \NFACETSRENTNEW\ facets, \RENTFACETSHAVE\ a local or on-prem first stage, and at \TBHeadAcc\% the system that wins differs between the bases, as it does among the Qwen3.8-27B systems of \S\ref{sec:middleware}.

Two tiers are left out of this plan space: GLM-5.2, whose energy comes from an earlier run than the runs that grade it, and MiniMax-M3, whose five-run record carries no failure flags for the escalation signal to read.

The configuration changes with the target: on owned hardware \LADDERNARROWN; on rented hardware \LADDERNARRENT.

\paragraph{Third, selection and reporting share a benchmark, and we measure the optimism this induces.} The headline plan is selected on the same task set it is reported on, under the local-by-default rule of \S\ref{sec:envelope}. To size what that costs, we split the \NTASKS\ tasks at random into halves 2{,}000 times, applied the rule on one half, and scored its choice on the other. The rule picks the headline plan on the full task set and in \HOPICK\ of splits; the chosen plan scored \HOIN\ on the half it was chosen on and \HOOUT\ on the half it was not, an optimism of \HOGAP\ points, and it stayed at least \RuleMinMult\ cheaper than the anchor on the held-out half in \HOCLEAR\ of splits. The headline plan itself scored \HOHEAD\ on held-out halves, 5th to 95th percentile \HOLO\ to \HOHI, so most of the optimism belongs to the selection rule rather than to the plan we report. The larger grid of Appendix~\ref{app:middleware} was not re-split, and its maximum carries the optimism stated there.

\paragraph{Fourth, the intervals cover sampling only.} The intervals of Tables~\ref{tab:cascade} and~\ref{tab:mac} are 95\% intervals over \KDEPTH\ runs of all \NTASKS\ tasks. Accuracy intervals use a normal approximation that inflates the binomial variance by each tier's measured correlation between a task's runs, which matches a percentile bootstrap over tasks to within half a point; energy intervals and the ratio between two machines are percentile bootstraps over tasks, resampling the same tasks for both machines; the headline's gap to GPT-6~Astra uses the normal approximation with the covariance implied by the discordance stated in \S\ref{sec:envelope}. A machine's accuracy is taken in its own weight format and at its own speed, so it includes the change the format causes and the solves lost to attempts that run past the per-task budget. None of these intervals covers uncertainty in the machine parameters themselves. Varying each machine's speed, power, and wall-energy conversion, the format change, and GLM-5.3's occupancy, time, and power on its eight H200s over the ranges their evidence supports (\MCNDRAWS\ draws, 5th to 95th percentile), the batched H200 draws \MCMacVsGPULo\ to \MCMacVsGPUHi\ times the 48\,GB laptop's joules per solved task and more than it in \MCMacAhead\ of draws, and the number of capability targets at which a local stage is cheapest is \MCLadderOwn\ of draws on owned hardware, and \MCLadderRent\ on rented hardware.

\end{document}